\documentclass[10pt,twocolumn,letterpaper]{article}
\def\arxivversion{}
\usepackage[pagenumbers]{cvpr}
\makeatletter
\patchcmd{\@maketitle}{\vskip .375in}{\vskip .12in}{}{\PackageWarning{arxiv}{title patch 1 failed}}
\patchcmd{\@maketitle}{\vspace*{24pt}}{\vspace*{16pt}}{}{\PackageWarning{arxiv}{title patch 2 failed}}
\patchcmd{\@maketitle}{\vspace*{12pt}}{\vspace*{6pt}}{}{\PackageWarning{arxiv}{title patch 3 failed}}
\makeatother
\usepackage{amsmath,amssymb,mathtools}
\usepackage{graphicx,booktabs,multirow,array,tabularx}
\usepackage{xspace,enumitem}
\usepackage{pifont,colortbl,pdfrender,tikz}
\usepackage{cuted}
\usepackage{placeins}
\graphicspath{{figures/}}
\newcommand{\richdoc}{DocGallery\xspace}

\newcolumntype{Y}{>{\raggedright\arraybackslash}X}

\definecolor{expMuted}{HTML}{63768A}
\definecolor{expHighlight}{HTML}{FFF2E6}

\newcommand{\expsetup}{\small\setlength{\tabcolsep}{4pt}\renewcommand{\arraystretch}{1.10}\captionsetup{justification=raggedright,singlelinecheck=false,skip=4pt}}
\newcolumntype{Z}{>{\centering\arraybackslash}X}
\definecolor{modelHighlight}{HTML}{F1EEFB}
\definecolor{tblYes}{HTML}{008080}
\definecolor{tblNo}{HTML}{CC0000}
\definecolor{tblPart}{HTML}{C77700}
\definecolor{tblBand}{HTML}{F4F4F4}
\definecolor{tblOurs}{HTML}{FFF0E0}
\definecolor{tblBar}{HTML}{367DBD}
\definecolor{tblTrack}{HTML}{E6E6E6}
\definecolor{tblHair}{HTML}{B8B8B8}
\newcommand{\tblmark}[2]{{\fontsize{9}{9}\selectfont\textcolor{#1}{\ding{#2}}}}
\newcommand{\tblyes}{\tblmark{tblYes}{51}}
\newcommand{\tblno}{\tblmark{tblNo}{55}}
\newcommand{\tblpart}{\tikz[baseline=-2.9pt]{\fill[tblPart] (0,2.6pt) arc (90:270:2.6pt) -- cycle;\draw[tblPart,line width=0.6pt] (0,0) circle (2.6pt);}}
\definecolor{dgInk}{HTML}{204A66}

\newcommand{\dgMiss}{--}
\newcommand{\modelicon}[1]{\raisebox{-1.8pt}{\includegraphics[width=10.5pt,height=10.5pt,keepaspectratio]{model_icons/#1}}\hspace{4pt}}

\renewcommand{\dbltopfraction}{0.95}
\renewcommand{\topfraction}{0.92}
\renewcommand{\textfraction}{0.03}
\usepackage{CJKutf8}

\definecolor{cvprblue}{rgb}{0.21,0.49,0.74}
\usepackage[pagebackref,breaklinks,colorlinks,allcolors=cvprblue]{hyperref}
\usepackage[capitalize,nameinlink,noabbrev]{cleveref}
\definecolor{dgTitle}{HTML}{2F3E8F}
\title{\raisebox{-8pt}[0pt][0pt]{\includegraphics[height=27pt]{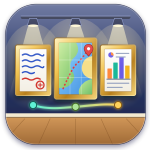}}\hspace{5pt}\textcolor{dgTitle}{DocGallery}: Diagnosing Multi-Hop Visual Reasoning\\in Rich Documents}
\usepackage{fontawesome5}
\newcommand{\projectpagename}{DocGallery.github.io}
\newcommand{\projectpage}{https://docgallery.github.io}
\newcommand{\au}[2]{\mbox{#1\textsuperscript{#2}}}
\newcommand{\aff}[2]{\mbox{\textsuperscript{#1}#2}}
\author{%
\au{Zhiheng Li}{1,2,3,12,*}\quad \au{Zongyi Li}{2}\quad \au{Hengrui Zhang}{4}\quad \au{Ziyu Su}{5}\quad \au{Jun Lan}{2,\dag}\\
\au{Beibei Zhang}{2,6}\quad \au{Yansi Li}{2,7}\quad \au{Linhan Cao}{2,7}\quad \au{Zhiyin Yu}{8}\quad \au{Jiaxian Chen}{3}\quad \au{Jianing Zhang}{6}\\
\au{Haobo Lin}{9}\quad \au{Hao Yu}{9}\quad \au{Kang Liu}{9}\quad \au{Linnan Zhao}{10}\quad \au{Huijia Zhu}{2}\quad \au{Weiqiang Wang}{2}\\
\au{Zongyang Ma}{3}\quad \au{Ziqi Zhang}{3}\quad \au{Chunfeng Yuan}{1,3,12,\ddag}\quad \au{Bing Li}{1,3,12}\quad \au{Weiming Hu}{1,3,11,12}\\[5pt]
{\normalsize \aff{1}{School of Artificial Intelligence, University of Chinese Academy of Sciences}}\\[-2pt]
{\normalsize \aff{2}{Ant Group}\quad \aff{3}{Institute of Automation, Chinese Academy of Sciences}}\\[-2pt]
{\normalsize \aff{4}{JLU}\quad \aff{5}{NWPU}\quad \aff{6}{NJU}\quad \aff{7}{SJTU}\quad \aff{8}{PKU}\quad \aff{9}{THU}\quad \aff{10}{XDU}\quad \aff{11}{ShanghaiTech}}\\[-2pt]
{\normalsize \aff{12}{Beijing Key Laboratory of Super Intelligent Security of Multi-Modal Information}}\\[1pt]
{\normalsize \textsuperscript{\dag}Project leader\quad \textsuperscript{\ddag}Corresponding author}\\[-2pt]
{\normalsize \texttt{lizhiheng2025@ia.ac.cn}\quad \texttt{cfyuan@nlpr.ia.ac.cn}}\\[3pt]
{\normalsize \textcolor{dgTitle}{\faGlobe}\ \textbf{Project Page:} \href{\projectpage}{\textcolor{dgTitle}{\textbf{\projectpagename}}}}%
}

\begin{document}
\maketitle
{\renewcommand{\thefootnote}{*}\footnotetext{Work done during an internship at Ant Group.}}
\begingroup
\setlength{\stripsep}{4pt}
\begin{strip}
\centering
\includegraphics[width=0.94\textwidth]{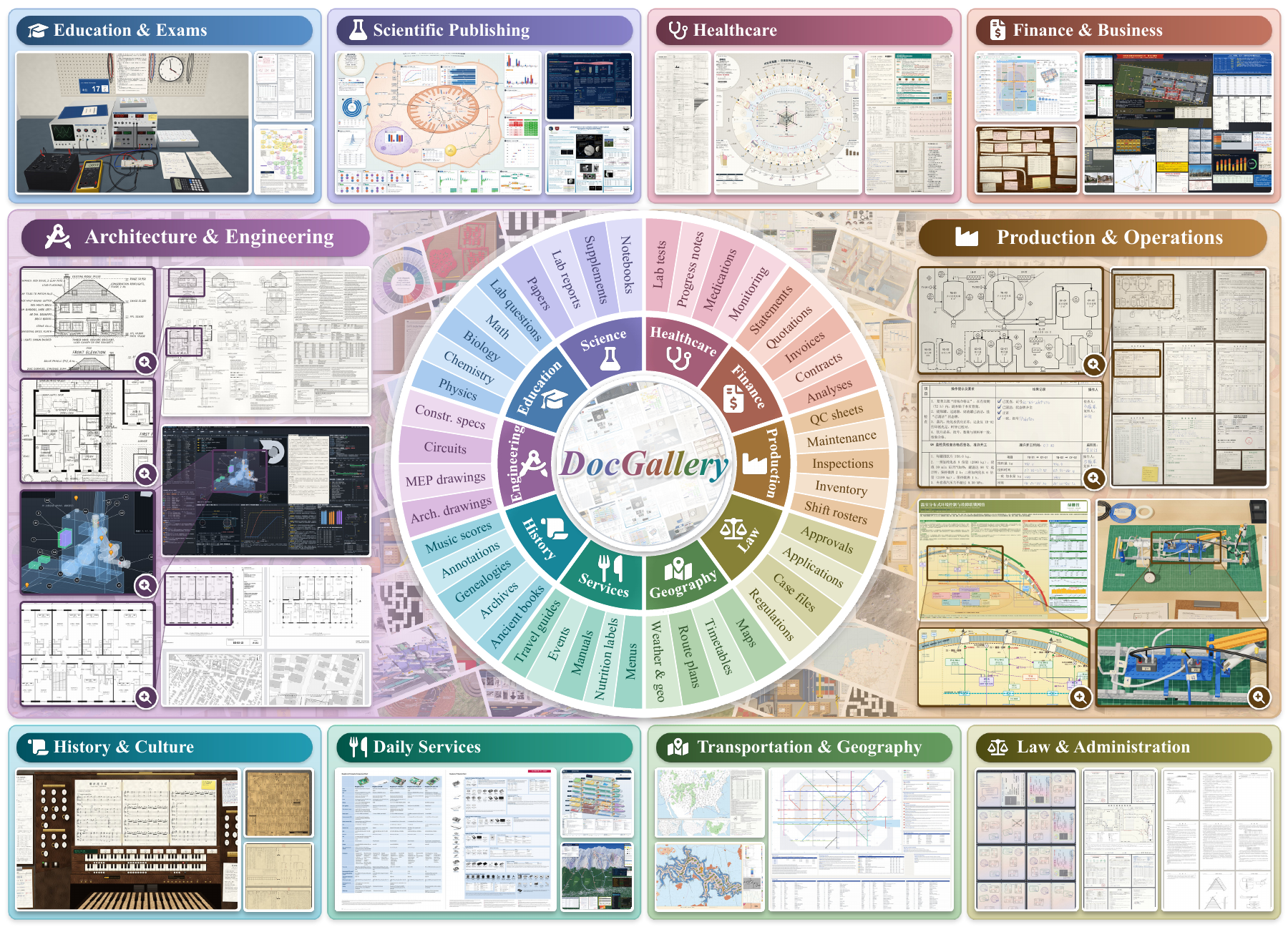}
\captionsetup{hypcap=false}
\captionof{figure}{\textbf{\richdoc at a glance.} Example documents from the ten domains; the wheel lists the document types of each domain. The two central panels show documents from architecture and engineering and from production and operations, with enlarged regions.}
\label{fig:teaser}
\captionsetup{hypcap=true}
\end{strip}
\endgroup
\clearpage %
\begin{abstract}
Multimodal models now obtain near-saturated scores on established document and chart benchmarks, which leaves little room to distinguish frontier systems or to identify where they still fail. We introduce \richdoc, a benchmark for multi-hop visual reasoning in rich documents. It comprises 120 documents rendered from agent-written source code, spanning maps, handwritten records, engineering drawings, and dense tables at a mean resolution of 7,655$\times$6,106 pixels, and 932 questions that each require composing evidence from several regions of a page. Reference answers are computed by programs, and each question comes with its evidence regions and intermediate results. Across 18 frontier models, accuracy ranges from 40.2\% to 88.7\%. Accuracy declines with the length of the evidence chain, by 9 to 42 points between questions with at most three hops and those with ten or more. The more accurate models also reason more efficiently: the four most accurate models produce 638 to 1,883 output tokens per question on average, whereas three of the five lowest-scoring models produce over 18,000 and exhaust their budget on more than half of the questions. On all questions, tool access removes about a fifth of the errors of Claude Fable 5.2, GPT-6.1 Sol, and Claude Opus 5.5. \richdoc thus leaves clear headroom: no model exceeds 81\% on questions with ten or more hops, and fourteen of the 18 models trail the leading model by 14 to 48 points.
\end{abstract}

\setcounter{dbltopnumber}{1}
\begin{table*}[t]
\centering
\captionsetup{justification=raggedright,singlelinecheck=false,skip=5pt}
\caption{\textbf{Benchmark images, question-linked regions, and diagnostic resources.}}
\label{tab:related-work}
\begingroup
\fontsize{8}{9.6}\selectfont
\setlength{\tabcolsep}{1.8pt}
\renewcommand{\arraystretch}{1.13}
\newcommand{\rdpending}{--}
\newcommand{\rdtimes}{\kern0.6pt\texttimes\kern0.6pt}
\newcommand{\rdcite}[1]{\citep{#1}}
\newcommand{\rdh}[1]{\textbf{#1}}
\newcommand{\rds}[1]{{\fontsize{7.5}{8.5}\selectfont\textbf{#1}}}
\definecolor{rdHead}{HTML}{E4EAF3}
\ifdefined\rdHeadH\else\newlength{\rdHeadH}\fi
\setbox0=\hbox{\rule{0pt}{\arraystretch\ht\strutbox}\rule[-\arraystretch\dp\strutbox]{0pt}{0pt}\rds{\shortstack{Resolution\\(px)}}\rds{\shortstack{Small\\text (\%)}}\rds{\shortstack{Evidence\\span (\%)}}\rds{\shortstack{Map/\\plan}}\rds{\shortstack{Form/\\record}}\rds{\shortstack{Multi-\\hop}}}
\setlength{\rdHeadH}{\dimexpr\arraystretch\dimexpr\ht\strutbox+\dp\strutbox\relax+\ht0+\dp0+2\belowrulesep+2\aboverulesep+\cmidrulewidth\relax}
\begin{tabularx}{\textwidth}{X c ccc cccccc ccc}
\toprule
\noalign{\vskip-\belowrulesep{\color{rdHead}\hrule height\rdHeadH}\vskip-\dimexpr\rdHeadH-\belowrulesep\relax}
\multirow{2}{*}[-2.2pt]{\rdh{Benchmark}} & \multirow{2}{*}[-2.2pt]{\rdh{Publication}} & \multicolumn{3}{c}{\rdh{Measured statistics}} & \multicolumn{6}{c}{\rdh{Visual content}} & \multicolumn{3}{c}{\rdh{Diagnostic resources}} \\
\cmidrule(lr){3-5}\cmidrule(lr){6-11}\cmidrule(lr){12-14}
 & & \rds{\shortstack{Resolution\\(px)}} & \rds{\shortstack{Small\\text (\%)}} & \rds{\shortstack{Evidence\\span (\%)}} & \rds{Table} & \rds{Chart} & \rds{\shortstack{Map/\\plan}} & \rds{Diagram} & \rds{\shortstack{Form/\\record}} & \rds{Scene} & \rds{\shortstack{Multi-\\hop}} & \rds{Region} & \rds{Exec.} \\
\midrule
\mbox{DocVQA~\rdcite{docvqa2021}} & WACV'21 & 1,764\rdtimes 2,071 & 2.1 & 0.82 & \tblyes & \tblyes & \tblyes & \tblyes & \tblyes & \tblyes & \tblno & \tblno & \tblno \\
\rowcolor{tblBand}
\mbox{ChartQA~\rdcite{chartqa2022}} & ACL-F'22 & 757\rdtimes 602 & 0.4 & \underline{38.03} & \tblno & \tblyes & \tblno & \tblno & \tblno & \tblno & \tblpart & \tblno & \tblno \\
\mbox{InfographicVQA~\rdcite{infographicvqa2022}} & WACV'22 & 1,227\rdtimes 2,800 & \underline{58.5} & 5.37 & \tblyes & \tblyes & \tblyes & \tblyes & \tblno & \tblyes & \tblpart & \tblno & \tblno \\
\rowcolor{tblBand}
\mbox{TAT-DQA~\rdcite{tatdqa2022}} & ACM MM'22 & 1,282\rdtimes 1,661\rlap{\textsuperscript{\textdagger}} & 8.2 & 0.18 & \tblyes & \tblyes & \tblno & \tblno & \tblno & \tblyes & \tblpart & \tblpart & \tblpart \\
\mbox{DUDE~\rdcite{dude2023}} & ICCV'23 & 2,035\rdtimes 2,113\rlap{\textsuperscript{\textdagger}} & 5.8 & 0.59 & \tblyes & \tblyes & \tblyes & \tblyes & \tblyes & \tblyes & \tblyes & \tblpart & \tblno \\
\rowcolor{tblBand}
\mbox{SlideVQA~\rdcite{slidevqa2023}} & AAAI'23 & 1,024\rdtimes 680 & 6.4 & 9.57 & \tblyes & \tblyes & \tblyes & \tblyes & \tblyes & \tblyes & \tblyes & \tblno & \tblpart \\
\mbox{MMLongBench-Doc~\rdcite{mmlongbenchdoc2024}} & NeurIPS'24 & 1,277\rdtimes 1,421\rlap{\textsuperscript{\textdagger}} & 9.3 & 0.81 & \tblyes & \tblyes & \tblyes & \tblyes & \tblyes & \tblyes & \tblpart & \tblno & \tblno \\
\rowcolor{tblBand}
\mbox{CoSyn~\rdcite{cosyn2025}} & ACL'25 & 1,343\rdtimes 1,160 & 3.5 & 13.71 & \tblyes & \tblyes & \tblno & \tblyes & \tblyes & \tblno & \tblyes & \tblpart & \tblno \\
\mbox{DocBench~\rdcite{docbench2025}} & KnowledgeNLP'25 & 1,330\rdtimes 1,713\rlap{\textsuperscript{\textdagger}} & 14.1 & 1.16 & \tblyes & \tblyes & \tblyes & \tblyes & \tblyes & \tblyes & \tblno & \tblno & \tblno \\
\rowcolor{tblBand}
\mbox{LongDocURL~\rdcite{longdocurl2025}} & ACL'25 & 613\rdtimes 722\rlap{\textsuperscript{\textdagger}} & 9.2 & 13.37 & \tblyes & \tblyes & \tblyes & \tblyes & \tblyes & \tblyes & \tblpart & \tblyes & \tblno \\
\mbox{M-LongDoc~\rdcite{mlongdoc2025}} & EMNLP'25 & 1,044\rdtimes 1,468\rlap{\textsuperscript{\textdagger}} & 3.8 & 27.33 & \tblyes & \tblyes & \tblyes & \tblyes & \tblyes & \tblyes & \tblno & \tblno & \tblno \\
\rowcolor{tblBand}
\mbox{M3DocVQA~\rdcite{m3docvqa2025}} & ICCVW'25 & 1,224\rdtimes 1,584\rlap{\textsuperscript{\textdagger}} & 1.2 & 0.28 & \tblyes & \tblyes & \tblyes & \tblyes & \tblno & \tblyes & \tblyes & \tblno & \tblno \\
\mbox{MMCR~\rdcite{mmcr2025}} & ICCV'25 & 1,207\rdtimes 1,570 & 14.0 & 18.58 & \tblyes & \tblyes & \tblno & \tblyes & \tblno & \tblyes & \tblpart & \tblno & \tblno \\
\rowcolor{tblBand}
\mbox{Chartography~\rdcite{chartography2026}} & ECCVW'26 & \rdpending & \rdpending & \rdpending & \tblno & \tblyes & \tblyes & \tblyes & \tblno & \tblno & \tblpart & \tblno & \tblno \\
\mbox{CRIT~\rdcite{crit2026}} & CVPR'26 & 511\rdtimes 287 & 3.3 & 3.12 & \tblyes & \tblyes & \tblno & \tblyes & \tblno & \tblyes & \tblyes & \tblno & \tblno \\
\rowcolor{tblBand}
\mbox{DocHop~\rdcite{dochop2026}} & ICML'26 & \underline{2,977\rdtimes 4,210} & 35.3 & 33.67 & \tblno & \tblyes & \tblno & \tblno & \tblno & \tblno & \tblyes & \tblno & \tblyes \\
\mbox{DocHop-QA~\rdcite{dochopqa2026}} & EMNLP'26 & 1,269\rdtimes 1,660\rlap{\textsuperscript{\textdagger}} & 9.3 & 22.23 & \tblyes & \tblyes & \tblyes & \tblyes & \tblno & \tblyes & \tblyes & \tblyes & \tblno \\
\rowcolor{tblBand}
\mbox{DocMIDE~\rdcite{docmide2026}} & arXiv'26 & 1,255\rdtimes 2,093 & 0.3 & 4.91 & \tblyes & \tblno & \tblno & \tblno & \tblyes & \tblno & \tblyes & \tblno & \tblpart \\
\mbox{GDP.pdf~\rdcite{gdppdf2026}} & arXiv'26 & \rdpending & \rdpending & \rdpending & \tblyes & \tblyes & \tblyes & \tblno & \tblyes & \tblno & \tblpart & \tblno & \tblno \\
\rowcolor{tblBand}
\mbox{MADQA~\rdcite{madqa2026}} & ICML'26 & 1,794\rdtimes 2,163\rlap{\textsuperscript{\textdagger}} & 13.0 & 0.29 & \tblyes & \tblyes & \tblyes & \tblyes & \tblyes & \tblyes & \tblyes & \tblno & \tblno \\
\mbox{MMDocBench~\rdcite{mmdocbench2026}} & MMM'26 & 1,119\rdtimes 1,432 & 4.4 & 0.31 & \tblyes & \tblyes & \tblyes & \tblyes & \tblyes & \tblyes & \tblpart & \tblyes & \tblno \\
\rowcolor{tblBand}
\mbox{OfficeQA Pro~\rdcite{officeqapro2026}} & arXiv'26 & \rdpending & \rdpending & \rdpending & \tblyes & \tblyes & \tblno & \tblno & \tblno & \tblno & \tblpart & \tblno & \tblno \\
\mbox{SynthDocBench~\rdcite{synthdocbench2026}} & COLM'26 & 1,192\rdtimes 1,686\rlap{\textsuperscript{\textdagger}} & 9.4 & 3.69 & \tblyes & \tblyes & \tblno & \tblyes & \tblno & \tblno & \tblyes & \tblno & \tblno \\
\midrule
\rowcolor{tblOurs}
\mbox{\textbf{DocGallery (Ours)}} & -- & \textbf{7,655\rdtimes 6,106} & \textbf{77.1} & \textbf{46.01} & \tblyes & \tblyes & \tblyes & \tblyes & \tblyes & \tblyes & \tblyes & \tblyes & \tblyes \\
\bottomrule
\end{tabularx}
\par\vspace{3pt}
\parbox{\dimexpr\textwidth-2\tabcolsep\relax}{\fontsize{7.6}{9.2}\selectfont
\textbf{Statistics.} Small text is the mean share of OCR lines with height $\leq$1\% of the long edge. Evidence span is the median percentage of page area enclosed by the bounding rectangle of a question's evidence regions (some from~\citep{iyengar2026dragon,trig2025}). \textbf{Highest} and \underline{second highest} in each column. \textsuperscript{\textdagger}PDF render. A dash marks a gated release that was not measured.
\textbf{Visual content.} \tblyes~documented, \tblno~no example found.
\textbf{Diagnostic resources.} \tblyes~reported, \tblpart~partial, \tblno~unreported.}
\endgroup
\end{table*}
\begin{figure*}[t]
\centering
\includegraphics[width=\textwidth]{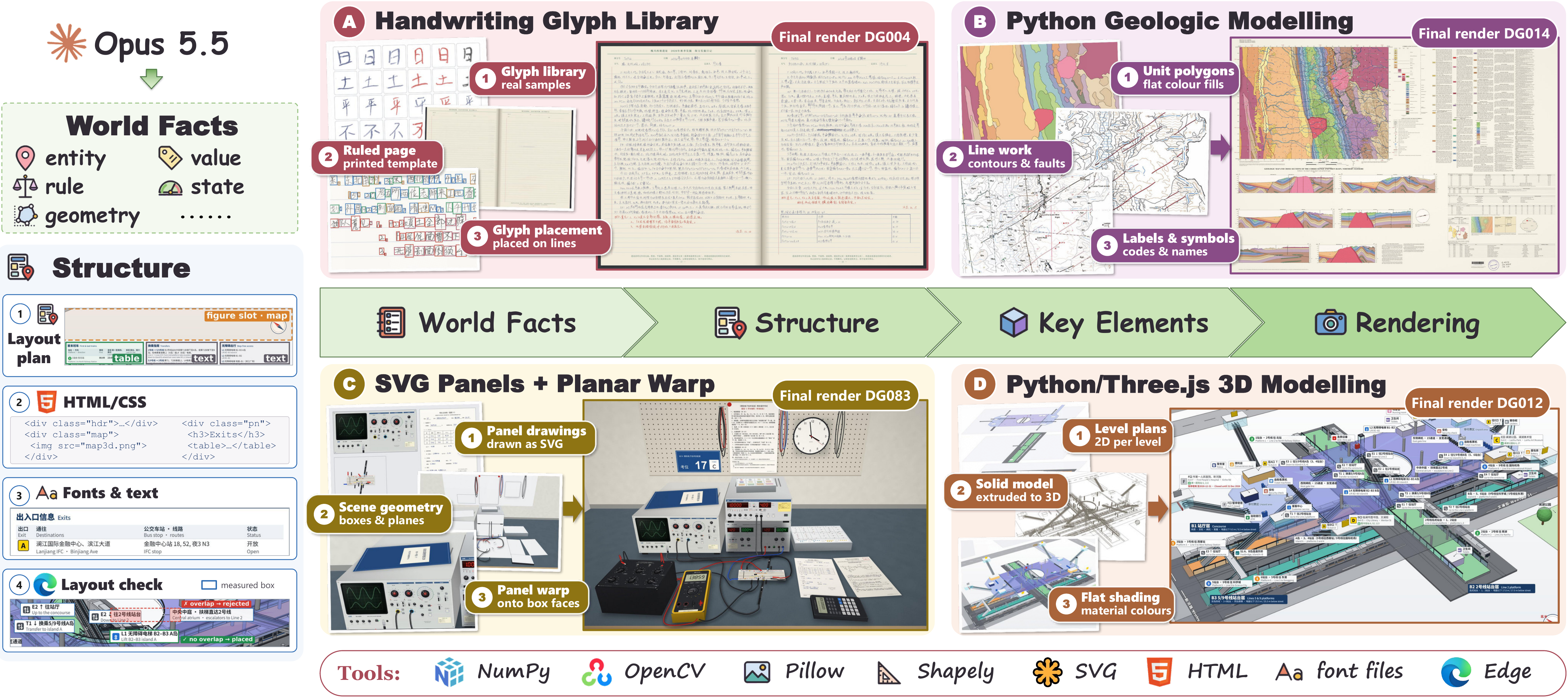}
\caption{\textbf{From a fact ledger to a document image.} Left: the structure of a document. Right: construction steps and final renders of (A) handwritten entries (DG004), (B) a geologic map (DG014), (C) instrument panels (DG083), and (D) a station model (DG012).}
\label{fig:document-rendering}
\end{figure*}
\begin{figure*}[t]
\centering
\includegraphics[width=\textwidth]{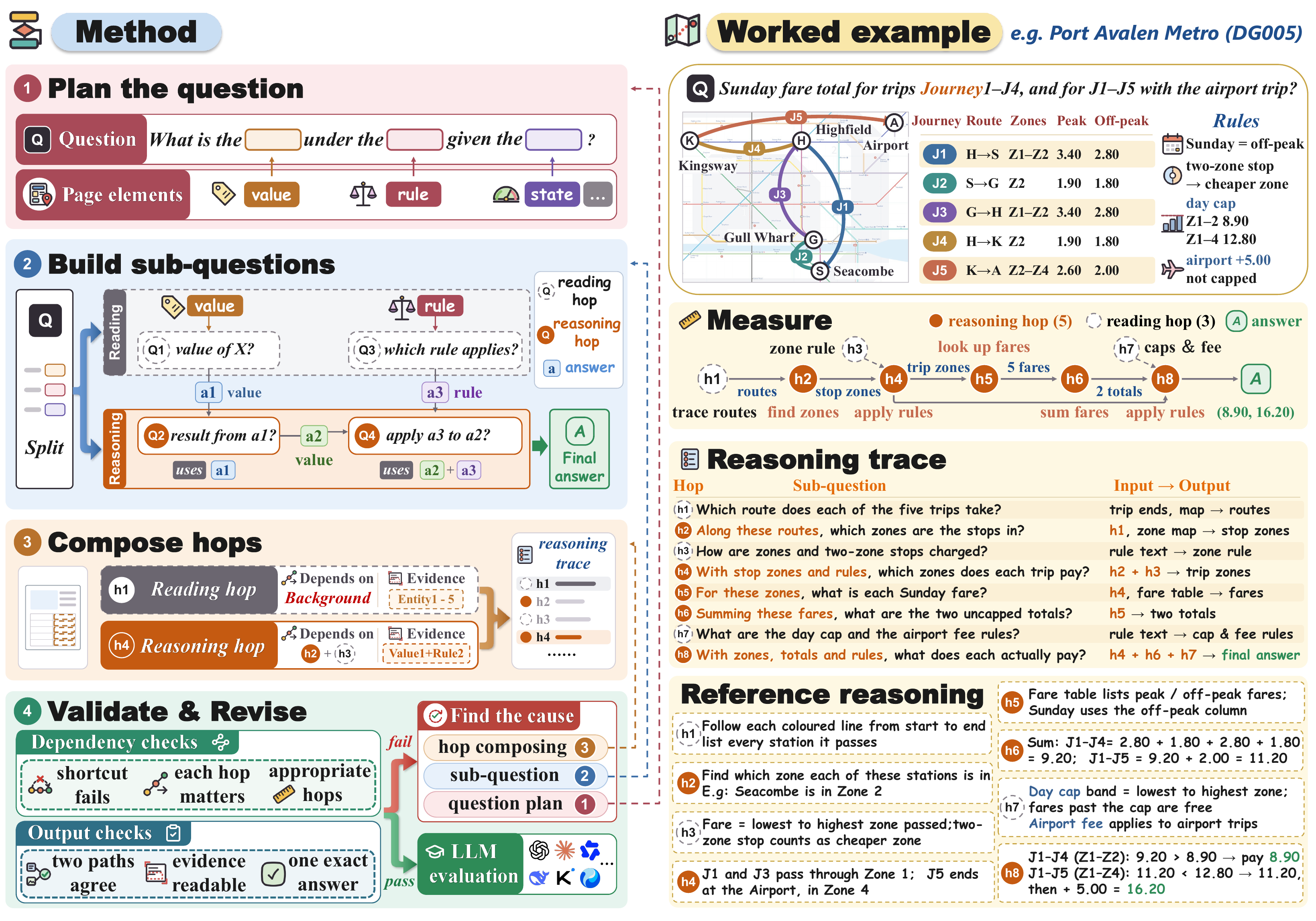}
\caption{\textbf{Multi-hop question construction.} Left: a question is planned, split into reading and reasoning sub-questions, composed into hops, and validated; failed checks return to the step at fault. Right: an eight-hop example on a metro fare document (DG005).}
\label{fig:pipeline}
\end{figure*}
\begin{table*}[t]
\centering
\expsetup
\caption{\textbf{Main results on \richdoc.} Accuracy (\%) without tools on the 932 questions, for all questions and by number of hops (93, 411, 328, and 100 questions). Tokens is the mean number of output tokens per question, reasoning included, and Capped is the share (\%) of questions that reached the 25,600-token cap. With tools: on a 93-question subset, in Claude Code for the Claude models and in Codex for the others; tokens include tool rounds, and $\Delta$ is the change against the run without tools on the same questions (points of accuracy, output tokens). \textbf{Best} and \underline{second best} model.}
\label{tab:dg_main}
\label{tab:dg_tools}
\setlength{\tabcolsep}{2.4pt}
\renewcommand{\arraystretch}{1.03}
\definecolor{dgHead}{HTML}{E4EAF3}
\definecolor{dgGood}{HTML}{008080}
\definecolor{dgBad}{HTML}{D9480F}
\definecolor{dgHuman}{HTML}{EDF1F7}
\ifdefined\dgRow\else\newlength{\dgRow}\newlength{\dgHeadH}\fi
\setlength{\dgRow}{\dimexpr\arraystretch\dimexpr\ht\strutbox+\dp\strutbox\relax\relax}
\setlength{\dgHeadH}{\dimexpr3\dgRow+3\aboverulesep+3\belowrulesep+2\cmidrulewidth\relax}
\providecommand{\dgBand}[2]{\noalign{{\color{#1}\hrule height#2}\vskip-#2}}
\begin{tabular*}{\textwidth}{@{}l@{\extracolsep{\fill}}*{14}{c}@{}}
\toprule
\noalign{\vskip-\belowrulesep{\color{dgHead}\hrule height\dgHeadH}\vskip-\dimexpr\dgHeadH-\belowrulesep\relax}
\multirow{3}{*}[-3pt]{\textbf{Model}} & \multirow{3}{*}[-3pt]{\textbf{Effort}} & \multicolumn{2}{c}{\multirow{2}{*}[-1.5pt]{\textbf{Parameters}}} & \multicolumn{7}{c}{\textbf{Without tools}} & \multicolumn{4}{c}{\multirow{2}{*}[-1.5pt]{\textbf{With tools}}} \\
\cmidrule(lr){5-11}
 & & & & \multicolumn{5}{c}{\textbf{Accuracy (\%)}} & \multicolumn{2}{c}{\textbf{Reasoning}} & & & & \\
\cmidrule(lr){3-4}\cmidrule(lr){5-9}\cmidrule(lr){10-11}\cmidrule(l){12-15}
 & & \textbf{Total} & \textbf{Active} & \textbf{All\,$\boldsymbol{\uparrow}$} & \textbf{1--3} & \textbf{4--6} & \textbf{7--9} & \textbf{10+} & \textbf{Tokens} & \textbf{Capped\,(\%)} & \textbf{Acc.} & $\boldsymbol{\Delta}$ & \textbf{Tokens} & $\boldsymbol{\Delta}$ \\
\midrule
\mbox{\modelicon{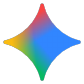}\textcolor{black}{Gemini 4 Argon}} & high & \dgMiss & \dgMiss & \textbf{88.72} & \underline{95.70} & \textbf{91.46} & \textbf{86.28} & \underline{79.00} & \phantom{0}1,883 & \phantom{0}0.5 & 86.02 & \phantom{0}\textcolor{dgBad}{$\downarrow$5.38} & \phantom{0}2,717 & \phantom{0,}\textcolor{dgBad}{$\uparrow$945} \\
\dgBand{tblBand}{\dgRow}
\mbox{\modelicon{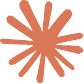}\textcolor{black}{Claude Fable 5.2}} & high & \dgMiss & \dgMiss & \underline{86.27} & 90.32 & \underline{86.62} & \textbf{86.28} & \textbf{81.00} & \phantom{0}1,066 & \phantom{0}0.0 & 91.40 & \phantom{0}\textcolor{dgGood}{$\uparrow$5.38} & \phantom{0}1,012 & \phantom{0,0}\textcolor{dgGood}{$\downarrow$55} \\
\mbox{\modelicon{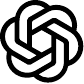}\textcolor{black}{GPT-6.1 Sol}} & high & \dgMiss & \dgMiss & 82.30 & \textbf{96.77} & 85.40 & 77.74 & 71.00 & \phantom{00,}638 & \phantom{0}0.0 & 80.65 & \phantom{0}\textcolor{dgBad}{$\downarrow$4.30} & \phantom{0}1,417 & \phantom{0,}\textcolor{dgBad}{$\uparrow$853} \\
\dgBand{tblBand}{\dgRow}
\mbox{\modelicon{claude.pdf}\textcolor{black}{Claude Opus 5.5}} & high & \dgMiss & \dgMiss & 80.58 & 86.02 & 84.43 & \underline{78.05} & 68.00 & \phantom{0}1,424 & \phantom{0}0.1 & 84.95 & \phantom{0}0.00 & \phantom{00,}743 & \phantom{0,}\textcolor{dgGood}{$\downarrow$717} \\
\mbox{\modelicon{gemini.pdf}\textcolor{black}{Gemini 3.8 Flash}} & high & \dgMiss & \dgMiss & 74.36 & 88.17 & 79.81 & 71.04 & 50.00 & \phantom{0}9,000 & \phantom{0}5.3 & 81.72 & \phantom{0}\textcolor{dgGood}{$\uparrow$5.38} & 10,434 & \textcolor{dgBad}{$\uparrow$2,437} \\
\dgBand{tblBand}{\dgRow}
\mbox{\modelicon{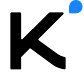}\textcolor{black}{Kimi K3.1 Pro}} & high & 2.8T & 104B & 72.75 & 83.87 & 78.83 & 66.77 & 57.00 & \phantom{0}3,149 & \phantom{0}0.3 & 78.49 & \phantom{0}\textcolor{dgGood}{$\uparrow$4.30} & \phantom{0}2,416 & \phantom{0,}\textcolor{dgGood}{$\downarrow$462} \\
\mbox{\modelicon{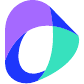}\textcolor{black}{Seed-2.1-Pro}} & high & \dgMiss & \dgMiss & 71.57 & 83.87 & 77.13 & 68.29 & 48.00 & \phantom{0}9,162 & 13.0 & 59.14 & \phantom{0}\textcolor{dgBad}{$\downarrow$7.53} & \phantom{0}9,376 & \textcolor{dgBad}{$\uparrow$1,187} \\
\dgBand{tblBand}{\dgRow}
\mbox{\modelicon{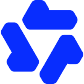}\textcolor{black}{Qwen3.8-Max}} & xhigh & 2.4T & 95B & 65.45 & 77.42 & 72.26 & 61.28 & 40.00 & \phantom{0}8,510 & \phantom{0}0.0\rlap{\textsuperscript{\P}} & 77.42 & \phantom{0}\textcolor{dgGood}{$\uparrow$8.60} & 10,968 & \textcolor{dgBad}{$\uparrow$3,202} \\
\mbox{\modelicon{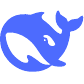}\textcolor{black}{DeepSeek-Flash}} & high & 552B\rlap{\textsuperscript{*}} & 16B & 60.41 & 66.67 & 67.64 & 56.40 & 38.00 & 11,447 & 18.7 & 68.82 & \phantom{0}\textcolor{dgGood}{$\uparrow$1.08} & 10,753 & \textcolor{dgBad}{$\uparrow$1,234} \\
\dgBand{tblBand}{\dgRow}
\mbox{\modelicon{qwen.pdf}\textcolor{black}{Qwen3.8-27B}} & xhigh & 27B & 27B & 57.08 & 69.89 & 65.21 & 52.13 & 28.00 & \phantom{0}9,472 & \phantom{0}0.0\rlap{\textsuperscript{\P}} & 56.99 & \phantom{0}\textcolor{dgBad}{$\downarrow$4.30} & 15,910 & \textcolor{dgBad}{$\uparrow$6,160} \\
\mbox{\modelicon{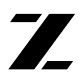}\textcolor{black}{GLM-5.3-Flash}} & high & 320B & 18B & 49.36 & 59.14 & 54.74 & 44.82 & 33.00 & \phantom{0}7,990 & 16.3 & 53.76 & \phantom{0}\textcolor{dgGood}{$\uparrow$4.30} & \phantom{0}8,101 & \phantom{0,}\textcolor{dgBad}{$\uparrow$110} \\
\dgBand{tblBand}{\dgRow}
\mbox{\modelicon{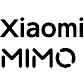}\textcolor{black}{MiMo-V2.6-Pro}} & on\rlap{\textsuperscript{\textdagger}} & 1.02T & 42B & 49.25 & 65.59 & 54.74 & 43.60 & 30.00 & 11,411 & 25.5 & 55.91 & \phantom{0}\textcolor{dgGood}{$\uparrow$4.30} & \phantom{0}6,506 & \textcolor{dgGood}{$\downarrow$4,894} \\
\mbox{\modelicon{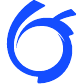}\textcolor{black}{Ling-3.2-Flash}} & on\rlap{\textsuperscript{\textdagger}} & 560B & 25B & 47.64 & 60.22 & 54.99 & 40.24 & 30.00 & 15,670 & 21.8 & 27.96 & \textcolor{dgBad}{$\downarrow$23.66} & 19,474 & \textcolor{dgBad}{$\uparrow$4,949} \\
\dgBand{tblBand}{\dgRow}
\mbox{\modelicon{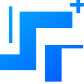}\textcolor{black}{Step 5 Preview}} & high & 600B & 27B & 42.60 & 52.69 & 50.12 & 36.28 & 23.00 & 14,764 & 31.4 & \phantom{0}9.68 & \textcolor{dgBad}{$\downarrow$33.33} & 19,938 & \textcolor{dgBad}{$\uparrow$5,838} \\
\mbox{\modelicon{doubao.pdf}\textcolor{black}{Seed-2.1-Turbo}} & high & \dgMiss & \dgMiss & 42.17 & 50.54 & 50.85 & 35.37 & 21.00 & 20,531 & 53.4 & 43.01 & \phantom{0}\textcolor{dgGood}{$\uparrow$2.15} & 15,565 & \textcolor{dgGood}{$\downarrow$5,000} \\
\dgBand{tblBand}{\dgRow}
\mbox{\modelicon{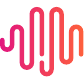}\textcolor{black}{MiniMax-M3.1-Flash}} & high & 428B & 23B & 40.45 & 55.91 & 46.96 & 32.93 & 24.00 & \phantom{0}8,996 & 11.7 & 45.16 & \phantom{0}\textcolor{dgGood}{$\uparrow$3.23} & 15,509 & \textcolor{dgBad}{$\uparrow$7,483} \\
\mbox{\modelicon{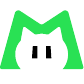}\textcolor{black}{LongCat-2.5}} & high & 1.6T & 48B & 40.24 & 56.99 & 47.69 & 32.62 & 19.00 & 18,101 & 51.1 & 32.26 & \textcolor{dgBad}{$\downarrow$10.75} & 16,805 & \phantom{0,}\textcolor{dgGood}{$\downarrow$375} \\
\dgBand{tblBand}{\dimexpr\dgRow+\aboverulesep\relax}
\mbox{\modelicon{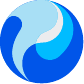}\textcolor{black}{Tencent Hy4}} & high & 770B\rlap{\textsuperscript{\S}} & 49B & 40.24 & 61.29 & 45.26 & 33.54 & 22.00 & 19,550 & 56.1 & 40.86 & \phantom{0}\textcolor{dgBad}{$\downarrow$4.30} & 18,262 & \phantom{0,}\textcolor{dgGood}{$\downarrow$592} \\
\bottomrule
\end{tabular*}\par\smallskip
\begin{minipage}{\textwidth}\footnotesize\raggedright
Parameters: total and per-token active counts disclosed by developers; a dash marks an undisclosed count. \textsuperscript{\textdagger}No effort levels; thinking is on. \textsuperscript{*}Backbone only, without the 196B Engram memory. \textsuperscript{\S}Hy4 preview. \textsuperscript{\P}Reasoning and answer are capped separately (\cref{sec:qwen_budget}). \textcolor{dgGood}{Teal}: favourable; \textcolor{dgBad}{coral}: unfavourable.
\end{minipage}
\end{table*}
\begin{figure*}[t]
\centering
\includegraphics[width=\textwidth]{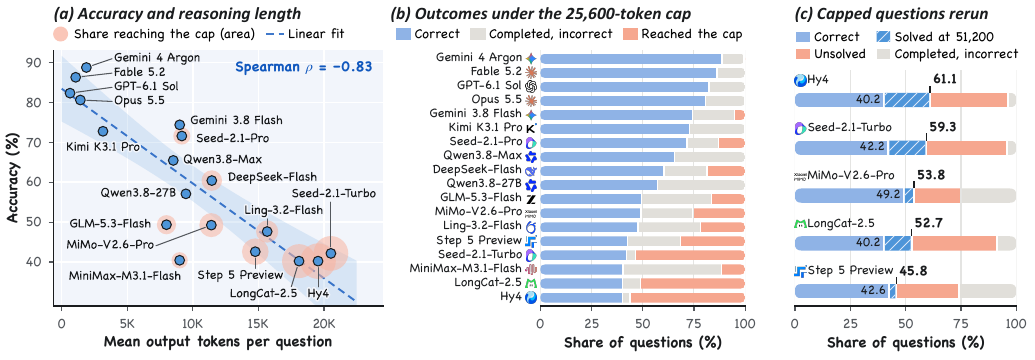}
\caption{\textbf{Reasoning length and outcomes.} (a) Accuracy against the mean number of output tokens per question, with a linear fit and its 95\% confidence band; the halo area is the share of questions that reached the cap. (b) Share of questions answered correctly, answered incorrectly, and left unanswered because the response reached the cap. Models are ordered by accuracy. (c) The same shares for the five models capped on more than 25\% of the questions, after every capped question is rerun with a cap of 51,200 tokens; the numbers give accuracy before and after the rerun.}
\label{fig:cost}
\end{figure*}
\begin{figure*}[t]
\centering
\includegraphics[width=\textwidth]{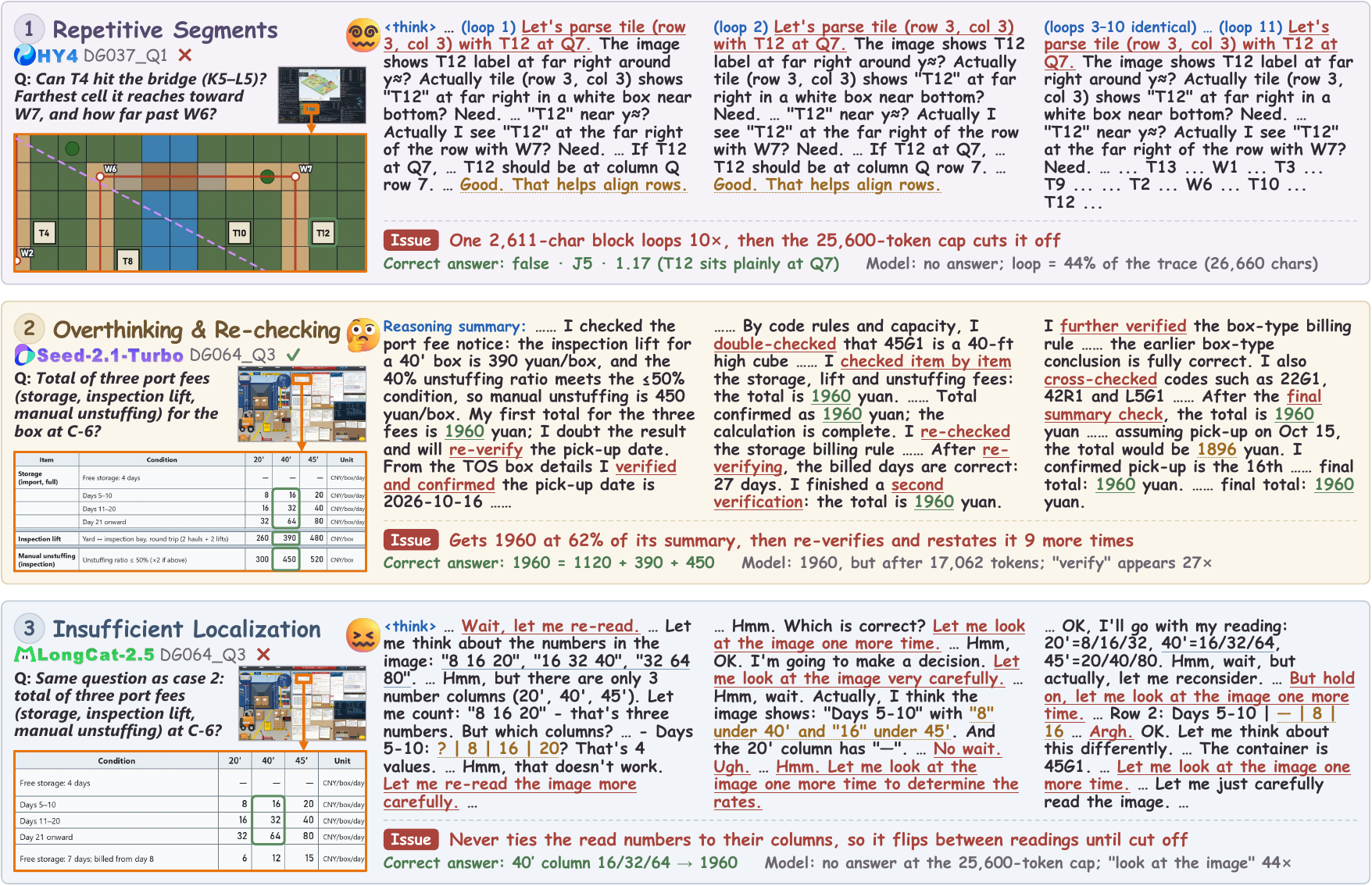}
\caption{\textbf{Patterns in long reasoning traces.} (1) Hy4 repeats one block of 2,611 characters ten times until the cap ends the response. (2) Seed-2.1-Turbo reaches the correct total at 62\% of its summary, then verifies and restates it nine more times. (3) LongCat-2.5 does not tie the numbers it reads to their columns and alternates between readings until the cap.}
\label{fig:long_cases}
\end{figure*}
\makeatletter
\let\arxiv@iinput\@iinput
\def\@iinput#1{%
  \@tempswafalse
  \ifnum\pdfstrcmp{#1}{tables/related_work_comparison}=0 \@tempswatrue\fi
  \ifnum\pdfstrcmp{#1}{tables/docgallery_main}=0 \@tempswatrue\fi
  \if@tempswa\expandafter\@gobble\else\expandafter\arxiv@iinput\fi{#1}}
\makeatother
\NewEnvironmentCopy{arxivfigurestar}{figure*}
\RenewDocumentEnvironment{figure*}{o +b}{}{}
\section{Introduction}
\label{sec:intro}

Multimodal models now carry out multi-step operations and cross-application tasks in real computer environments~\citep{gpt61sol2026,osworld2024}. Evaluation has moved with them: recent model releases lead with benchmarks of coding agents and delivered work, and image understanding takes up a small part of their reports~\citep{opus55systemcard2026,deepseekv41flash2026,step5preview2026}. The scores reported for it are high: those published for nine and eight recent models average 82.0\% on MMMU-Pro and 85.1\% on CharXiv reasoning~\citep{gpt61terrammmupro2026,kimik31pro2026,seed21eval2026,qwen38max2026,qwen3827b2026,minimaxm31flash2026,aammmupro2026}. \emph{Do these scores mean that image understanding is solved?}

These scores come from images that typically show a single chart or figure. The images in the tasks of such agents are often \emph{rich documents} such as reports, engineering drawings, forms, and maps, where small text, tables, and graphics share one high-resolution page~\citep{officeqapro2026,gdppdf2026}. An answer often depends on several places at once: on a metro fare sheet, the cost of a day of travel depends on the routes on the map, the zone fares in a table, and a daily cap in a note. We refer to reading each piece and carrying its result into the next as \emph{multi-hop visual reasoning}.

In this work, our goal is to measure how reliably frontier models perform multi-hop visual reasoning over rich documents and to identify what limits them. This requires a benchmark whose questions are difficult for these models and whose reference answers are exact. We address the following questions:
\begin{enumerate}[leftmargin=*,itemsep=1pt,topsep=3pt]
\item How can questions be made \textbf{difficult} enough to separate frontier models?
\item How can reference answers remain \textbf{exact} as pages become denser and reasoning chains longer?
\item What \textbf{limits} the accuracy of current models on such questions?
\end{enumerate}

Existing benchmarks of visual understanding leave these questions open. Established benchmarks no longer separate frontier models: on MMMU-Pro~\citep{mmmupro2025}, the scores published for nine recent models lie between 76.3\% and 87.7\%~\citep{gpt61terrammmupro2026,kimik31pro2026,seed21eval2026,qwen38max2026,aammmupro2026}. More recent benchmarks, such as OfficeQA Pro~\citep{officeqapro2026}, GDP.pdf~\citep{gdppdf2026}, and Chartography~\citep{chartography2026}, restore difficulty with manually written questions over Treasury bulletins, professional PDFs, and specialized charts. However, (1) they keep questions according to whether frontier models fail them, which ties difficulty to the models used for selection; (2) they rely on costly expert annotation and contain only 100 to 133 questions each; and (3) their size permits little analysis of what limits the models.

We introduce \richdoc (\cref{fig:teaser}), a benchmark for multi-hop visual reasoning in rich documents. Its documents are rendered from source code~\citep{cosyn2025,anydoc2026}, so every fact on a page is known in advance. Each question is built on these facts, which fixes its hops and its exact answer.

\paragraph{Construction (\S\ref{sec:construction}).}
A coding agent writes the source of each document: a ledger of facts, the layout in HTML and CSS, and dedicated code for elements such as handwriting, maps, and 3D scenes. Questions are planned over these facts and split into hops, and a question is accepted only when every hop affects the answer and an independent second program reproduces it. This design answers the first two questions: page density and the number of hops are set in the source, so difficulty requires no selection on model performance; and each answer is computed by a program, so exactness does not depend on annotation effort.

\paragraph{Dataset (\S\ref{sec:data}).}
\richdoc comprises 120 documents in ten domains, with a mean resolution of 7,655$\times$6,106 pixels, and 932 questions, of which 79\% require four to nine hops and 11\% require ten or more.

\paragraph{Evaluation (\S\ref{sec:results}).}
Across 18 frontier models, accuracy on \richdoc ranges from 40.2\% to 88.7\% (\cref{tab:dg_main}); Gemini 4 Argon and Claude Fable 5.2 lead with 88.7\% and 86.3\%. The nine models whose MMMU-Pro scores lie within 11.4 points span 41.8 points here (\cref{tab:existing}). Three findings show what limits accuracy. (1) \emph{Number of hops}, the steps of reading and derivation in a question's reference solution: accuracy falls with more hops, by 9 to 42 points between questions with at most three hops and those with ten or more. (2) \emph{Output tokens}, the length of a response with its reasoning: the more accurate models use fewer, on average 638 to 1,883 per question for the four most accurate, while three models exceed 18,000 and exhaust the budget on over half of the questions. (3) \emph{Tool access}, the option to run code on the image: tools help some models and hurt others. On all questions they remove about a fifth of the errors of Claude Fable 5.2, GPT-6.1 Sol, and Claude Opus 5.5, which still miss 11\% to 15\%; on a 93-question subset, nine of the 18 models gain 1 to 9 points and eight lose 4 to 33.

\section{Related Work}
\label{sec:related}

\paragraph{Document understanding benchmarks.}
Benchmarks of document understanding started from single images of scanned documents, charts, and infographics~\citep{docvqa2021,chartqa2022,infographicvqa2022} and have grown toward multi-page and long documents~\citep{dude2023,slidevqa2023,mmlongbenchdoc2024,longdocurl2025,mlongdoc2025}. Across this line of work, the individual page remains moderate in resolution and text density (\cref{tab:related-work}). More recent benchmarks raise difficulty through expert authoring and define their item sets through model outcomes: GDP.pdf~\citep{gdppdf2026} keeps a candidate question only when at least two frontier models fail it, Chartography~\citep{chartography2026} keeps a task only when at least one does, and the Pro split of OfficeQA~\citep{officeqapro2026} excludes questions that two frontier agents both answer correctly. \richdoc applies no such filter and raises difficulty through the page itself, which is larger and denser in small text than in any benchmark of \cref{tab:related-work}.

\begin{figure*}[t]
\centering
\includegraphics[width=\textwidth]{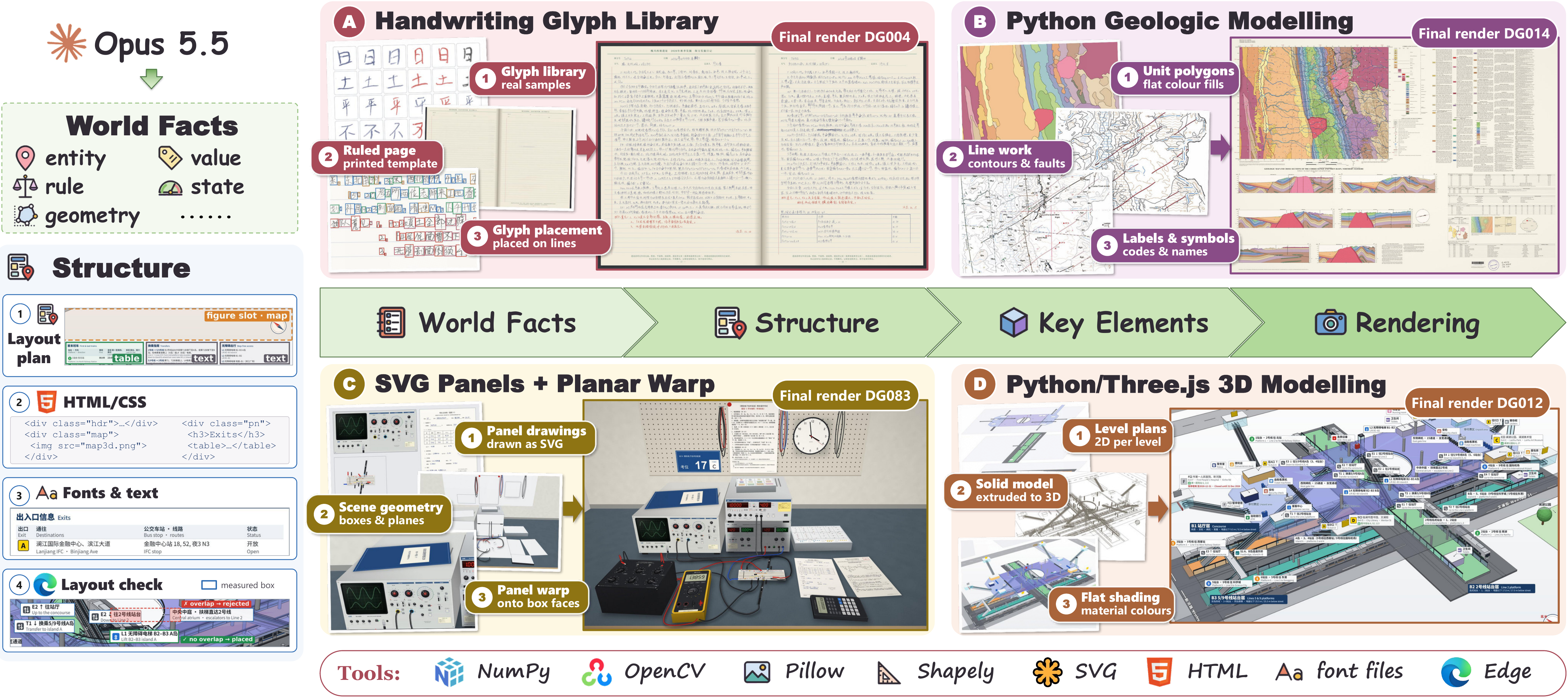}
\caption{\textbf{From a fact ledger to a document image.} Left: the structure of a document. Right: construction steps and final renders of (A) handwritten entries (DG004), (B) a geologic map (DG014), (C) instrument panels (DG083), and (D) a station model (DG012).}
\label{fig:document-rendering}
\end{figure*}

\paragraph{Multi-hop reasoning over documents.}
Multi-hop questions over documents mostly connect evidence across pages or documents. SlideVQA~\citep{slidevqa2023} asks them across the slides of a deck and M3DocVQA~\citep{m3docvqa2025} across documents, DocHop-QA~\citep{dochopqa2026} studies multimodal evidence integration across scientific documents, and MADQA~\citep{madqa2026} extends evaluation to agentic search over document collections. DocHop~\citep{dochop2026} controls logical depth to evaluate how models use context to select and combine chart information. \richdoc places the whole chain on one page: the evidence of every hop lies in the same high-resolution image. Of the benchmarks in \cref{tab:related-work}, three report question-linked evidence regions and one reports executable solutions; \richdoc provides both, with the intermediate result of every hop.

\paragraph{Code-rendered documents.}
CoSyn~\citep{cosyn2025} and AnyDoc~\citep{anydoc2026} generate diverse visual documents through code. SynthDocBench~\citep{synthdocbench2026} studies long-report comprehension with section- and chart-level evidence references. In \richdoc, the source that renders a page also yields the reference answers and the evidence of every hop (\cref{sec:construction}).

\section{The \richdoc Benchmark}
\label{sec:benchmark}
\label{sec:framework}

\subsection{Design Principle}
\label{sec:design}
A benchmark that separates frontier models and shows what limits them must meet three requirements: (1) \emph{difficulty}, with questions hard enough to separate these models without being selected by their failures; (2) \emph{exactness}, with reference answers that remain exact as pages become denser and reasoning chains longer; and (3) \emph{granularity}, with enough questions, each with its hops recorded, to analyze accuracy by the reasoning a question requires. Manual annotation makes the three costly to obtain together~\citep{officeqapro2026,gdppdf2026,chartography2026}. \richdoc meets them by rendering each document from source code that records the facts it displays. (1) Page density and the number of hops are set in the source, so difficulty requires no selection on model performance. (2) Each reference answer is computed from the recorded facts by a program, so exactness does not depend on annotation effort. (3) The same source records the hops, evidence regions, and intermediate results of every question. Whether the rendered page visibly supports each answer is verified separately (\cref{sec:quality}).

\subsection{Construction}
\label{sec:construction}
\label{sec:task}
\paragraph{Task.}
The input consists of a rendered document image and a question, and the model returns an answer in a prescribed format. Answering requires reading text or graphics, relating evidence across regions, and applying relations or rules specific to the document. Each question is associated with a dependency graph that connects visible facts to intermediate results and to the final answer. We refer to each step in this graph as a hop; the result of one hop determines what the next hop must read or compute, and the hop count of a question is the number of steps in its reference solution.

\paragraph{Document generation.}
Document generation has four steps (\cref{fig:document-rendering}). (1) \emph{World facts}: a fact ledger specifies the entities, values, rules, states, and spatial relations the document must present. (2) \emph{Structure}: a coding agent plans the layout, writes it in HTML and CSS, sets fonts and text, and checks the measured boxes for overlap. (3) \emph{Key elements}: content such as handwriting, maps, instrument panels, and 3D scenes is produced by dedicated code. For the field diary (DG004, panel A), the agent selects a handwriting sample for each character\ifdefined\arxivversion\ from the isolated characters of CASIA-HWDB1.1~\cite{casiahwdb2011}\fi, varies its shape, and places it on the ruled page; for the station diagram (DG012, panel D), it builds a 3D model from the concourse and platform plans and anchors bilingual labels to the rendered structures. (4) \emph{Rendering}: the source is rendered to the final image.

\begin{figure*}[t]
\centering
\includegraphics[width=\textwidth]{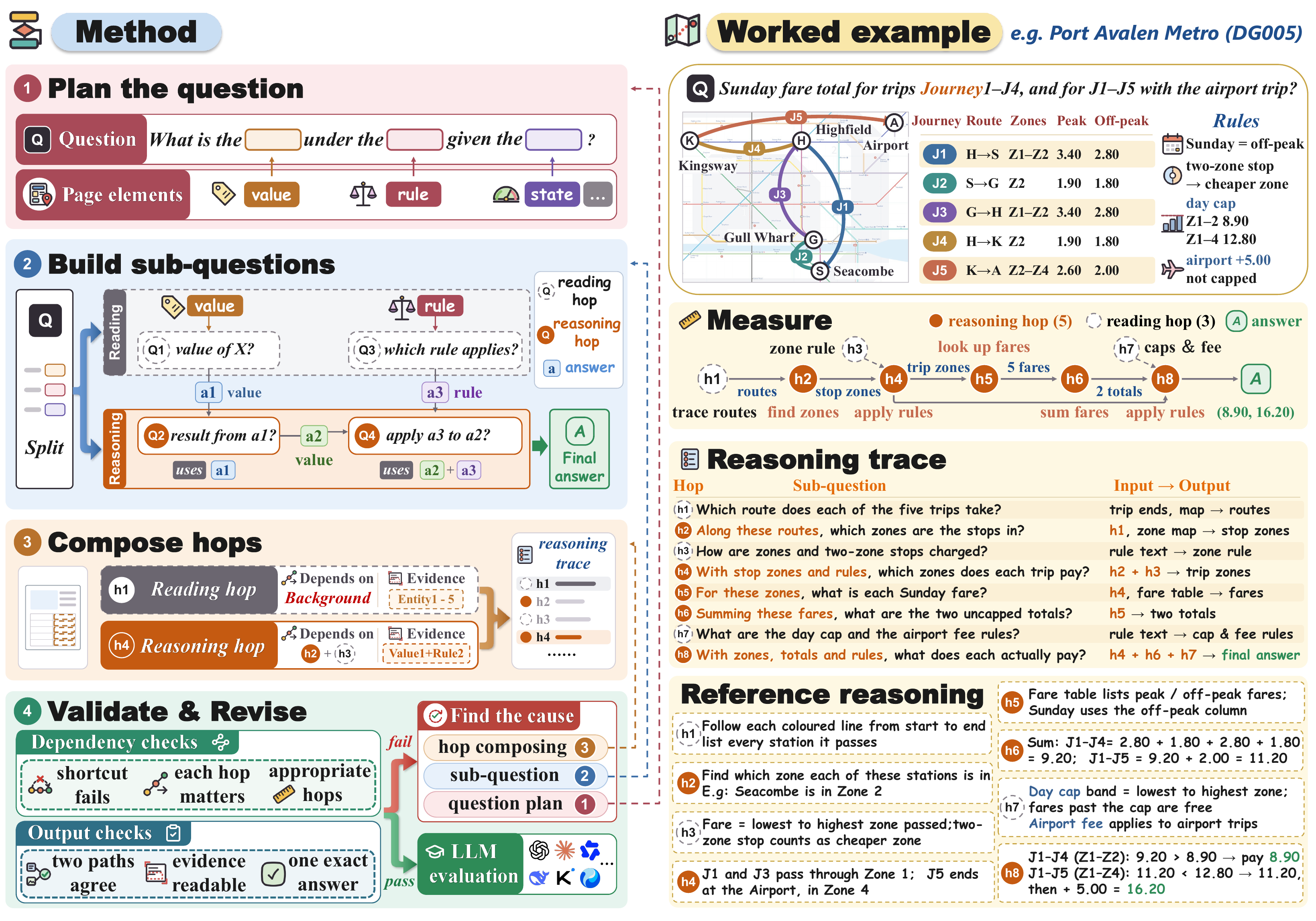}
\caption{\textbf{Multi-hop question construction.} Left: a question is planned, split into reading and reasoning sub-questions, composed into hops, and validated; failed checks return to the step at fault. Right: an eight-hop example on a metro fare document (DG005).}
\label{fig:pipeline}
\end{figure*}

\paragraph{Question construction.}
Question construction also has four steps (\cref{fig:pipeline}). (1) \emph{Plan}: a question is planned over facts of the page, such as values, rules, and states. (2) \emph{Build sub-questions}: the question is split into reading sub-questions, which take facts from the page, and reasoning sub-questions, which use earlier answers. (3) \emph{Compose hops}: each sub-question becomes a hop that records its dependencies and evidence regions. (4) \emph{Validate and revise}: every hop must affect the answer, a shortcut that skips a hop must fail, and the reference program and a second one, written separately with a different method, must agree on one exact answer; a failed check returns the question to the step at fault. For each question we retain an executable solution program, the reference answer and intermediate results it produces, and the locations of the evidence in the final image. Sections~\ref{sec:docgallery_records} and~\ref{sec:appendix_data}, with their tables and figures, are in the \ifdefined\arxivversion appendix\else supplementary material\fi.

\subsection{Quality Control}
\label{sec:quality}
Quality is checked at three levels. (1) \emph{Source}: agreement between solution programs establishes that a reference answer follows from the fact ledger. (2) \emph{Image}: we inspect each image as a whole for layout and region by region at native resolution for the legibility of the facts on which questions depend, and revise the source and render again when a check fails. (3) \emph{Human}: to test whether a page presents its evidence legibly and unambiguously, three graduate students who took no part in construction solve a sample of 93 questions, 10\% of each hop range, from the image alone (\cref{sec:human_reference}). An expert then grades their answers against the reference solutions and reviews the reference answers; the review found no error in the sampled questions or their reference answers.

\subsection{Statistics}
\label{sec:data}
\richdoc comprises 120 documents in ten domains (\cref{fig:teaser}) and 932 questions (\cref{tab:dg_stats}). The images average 7,655$\times$6,106 pixels, which at 300 dpi is a sheet of 65$\times$52 cm, between the A2 and A1 formats used for drawings and maps. On average 77.1\% of the recognized text lines in an image are at most 1\% of its long edge in height. This text is small relative to the page and of ordinary size in pixels: the median line is 41 pixels tall at native resolution, against 12 to 44 pixels in the benchmarks measured in \cref{tab:related-work} (\cref{sec:evidence-footprint}). The reference steps of a question cite a median of eight evidence boxes, which cover a median of 3.94\% of the image, while the smallest rectangle enclosing them covers 46.01\%; the evidence is small in area and dispersed across the page. The questions have at most three hops (93), four to six (411), seven to nine (328), or ten or more (100).

\section{Results and Analysis}
\label{sec:results}
\label{sec:analysis}
\label{sec:benchmark_evaluation}
\label{sec:experiments}

\subsection{Setup}
\label{sec:benchmark_setup}
We evaluate 18 recently released multimodal models (\cref{tab:dg_main}). Each model receives the document image and the question and has no tools. Pages are sent at a resolution at which their small text was verified to be legible, as overlapping tiles with an overview when they exceed a model's single-image limit (\cref{sec:protocol}). Reasoning effort is listed per model in \cref{tab:dg_main}. All models share a cap of 25,600 output tokens, reasoning included, and a response that reaches the cap without a final answer is scored as incorrect. A program scores the answers against the references; no model acts as a judge.

\subsection{Main Results}
\label{sec:main_benchmark}
Accuracy ranges from 40.24\% to 88.72\% (\cref{tab:dg_main}). Gemini 4 Argon and Claude Fable 5.2 lead with 88.72\% and 86.27\%, followed by GPT-6.1 Sol (82.30\%) and Opus 5.5 (80.58\%). Eight models answer fewer than half of the questions, and the leading model misses 11\% of them.

\begin{table}[t]
\centering
\expsetup
\caption{\textbf{Human solvers on a 93-question sample.} Accuracy (\%) from the image alone, by number of hops; Evidence: with the evidence regions marked. Minutes: mean time per question.}
\label{tab:human}
\footnotesize
\setlength{\tabcolsep}{3pt}
\renewcommand{\arraystretch}{1.06}
\definecolor{huHead}{HTML}{E4EAF3}
\ifdefined\huRow\else\newlength{\huRow}\newlength{\huHeadH}\fi
\setlength{\huRow}{\dimexpr\arraystretch\dimexpr\ht\strutbox+\dp\strutbox\relax\relax}
\setlength{\huHeadH}{\dimexpr\huRow+\belowrulesep+\aboverulesep\relax}
\renewcommand{\modelicon}[1]{\smash{\raisebox{-1.6pt}{\includegraphics[width=9.2pt,height=9.2pt,keepaspectratio]{model_icons/#1}}}\hspace{4pt}}
\begin{tabularx}{\columnwidth}{@{}X cccccc@{}}
\toprule
\noalign{\vskip-\belowrulesep{\color{huHead}\hrule height\huHeadH}\vskip-\dimexpr\huHeadH-\belowrulesep\relax}
\mbox{\modelicon{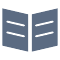}\textbf{Familiarity}} & \textbf{All} & \textbf{1--3} & \textbf{4--6} & \textbf{7--9} & \textbf{10+} & \textbf{Evidence} \\
\midrule
\mbox{\modelicon{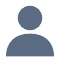}High} & 84.95 & 88.89 & 90.24 & 81.82 & 70.00 & 92.47 \\
\mbox{\modelicon{human.pdf}Medium} & 74.19 & 77.78 & 78.05 & 75.76 & 50.00 & 82.80 \\
\mbox{\modelicon{human.pdf}Low} & 63.44 & 66.67 & 73.17 & 60.61 & 30.00 & 78.49 \\
\noalign{{\color{huHead}\hrule height\dimexpr\huRow+\aboverulesep\relax}\vskip-\dimexpr\huRow+\aboverulesep\relax}
\mbox{\modelicon{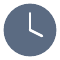}\textbf{Minutes}} & 22.0 & 10.7 & 20.1 & 24.6 & 31.2 & \dgMiss \\
\bottomrule
\end{tabularx}
\end{table}

\paragraph{Human reference.}
\label{sec:human_reference}
Three graduate students from different fields solve a 93-question sample from the image alone, with non-AI aids such as a calculator (\cref{sec:quality}); their familiarity with the subject matter of these questions is high, medium, and low (\cref{tab:human}). They answer 84.95\%, 74.19\%, and 63.44\% of the questions, in 22 minutes per question on average; Gemini 4 Argon and Fable 5.2 score above the first solver, and ten models score below the third. With the evidence regions marked, they gain 8 to 15 points (\cref{tab:dg_human}).

\begin{table}[t]
\centering
\expsetup
\caption{\textbf{The same models on established benchmarks and on \richdoc} (\%). MMMU-Pro and CharXiv reasoning scores without tools, as published by developers~\citep{gpt61terrammmupro2026,kimik31pro2026,seed21eval2026,qwen38max2026,qwen3827b2026,minimaxm31flash2026}. \textsuperscript{\textdagger}From another developer's model card. \textsuperscript{\textdaggerdbl}Independent run~\citep{aammmupro2026}.}
\label{tab:existing}
\footnotesize
\setlength{\tabcolsep}{3pt}
\renewcommand{\arraystretch}{1.06}
\definecolor{exHead}{HTML}{E4EAF3}
\definecolor{exBar}{HTML}{B9C6DA}
\definecolor{exBarDeep}{HTML}{6F86A8}
\definecolor{exOurs}{HTML}{F3B27C}
\definecolor{exOursDeep}{HTML}{D9480F}
\ifdefined\exW\else\newlength{\exW}\newlength{\exNum}\newlength{\exRow}\newlength{\exHeadH}\fi
\setlength{\exW}{22pt}
\settowidth{\exNum}{00.0}
\setlength{\exRow}{\dimexpr\arraystretch\dimexpr\ht\strutbox+\dp\strutbox\relax\relax}
\setlength{\exHeadH}{\dimexpr\exRow+\belowrulesep+\aboverulesep\relax}
\newcommand{\exCell}[3]{\makebox[\exNum][r]{#3}\hspace{4.5pt}\makebox[\exW][l]{\textcolor{#1}{\rule{#2\exW}{5.4pt}}}}
\newcommand{\exNone}{\makebox[\exNum][c]{\dgMiss}\hspace{4.5pt}\makebox[\exW][l]{}}
\renewcommand{\modelicon}[1]{\smash{\raisebox{-1.6pt}{\includegraphics[width=9.2pt,height=9.2pt,keepaspectratio]{model_icons/#1}}}\hspace{4pt}}
\begin{tabularx}{\columnwidth}{@{}X c c c@{}}
\toprule
\noalign{\vskip-\belowrulesep{\color{exHead}\hrule height\exHeadH}\vskip-\dimexpr\exHeadH-\belowrulesep\relax}
\textbf{Model} & \textbf{MMMU-Pro} & \textbf{CharXiv} & \textbf{\richdoc} \\
\midrule
\mbox{\modelicon{openai.pdf}\textcolor{black}{GPT-6.1 Sol}} & \exCell{exBar}{0.863}{86.3} & \exNone & \exCell{exOurs}{0.823}{82.3} \\
\mbox{\modelicon{claude.pdf}\textcolor{black}{Opus 5.5}} & \exCell{exBar}{0.877}{87.7\rlap{\textsuperscript{\textdagger}}} & \exCell{exBar}{0.921}{92.1\rlap{\textsuperscript{\textdagger}}} & \exCell{exOurs}{0.806}{80.6} \\
\mbox{\modelicon{kimi.pdf}\textcolor{black}{Kimi K3.1 Pro}} & \exCell{exBar}{0.841}{84.1} & \exCell{exBar}{0.890}{89.0} & \exCell{exOurs}{0.727}{72.7} \\
\mbox{\modelicon{doubao.pdf}\textcolor{black}{Seed-2.1-Pro}} & \exCell{exBar}{0.816}{81.6} & \exCell{exBar}{0.854}{85.4} & \exCell{exOurs}{0.716}{71.6} \\
\mbox{\modelicon{qwen.pdf}\textcolor{black}{Qwen3.8-Max}} & \exCell{exBar}{0.823}{82.3} & \exCell{exBar}{0.884}{88.4} & \exCell{exOurs}{0.655}{65.5} \\
\mbox{\modelicon{deepseek.pdf}\textcolor{black}{DeepSeek-Flash}} & \exCell{exBar}{0.806}{80.6\rlap{\textsuperscript{\textdagger}}} & \exCell{exBar}{0.770}{77.0\rlap{\textsuperscript{\textdagger}}} & \exCell{exOurs}{0.604}{60.4} \\
\mbox{\modelicon{qwen.pdf}\textcolor{black}{Qwen3.8-27B}} & \exCell{exBar}{0.763}{76.3\rlap{\textsuperscript{\textdaggerdbl}}} & \exCell{exBar}{0.837}{83.7} & \exCell{exOurs}{0.571}{57.1} \\
\mbox{\modelicon{doubao.pdf}\textcolor{black}{Seed-2.1-Turbo}} & \exCell{exBar}{0.801}{80.1} & \exCell{exBar}{0.825}{82.5} & \exCell{exOurs}{0.422}{42.2} \\
\mbox{\modelicon{minimax.pdf}\textcolor{black}{MiniMax-M3.1-Flash}} & \exCell{exBar}{0.791}{79.1\rlap{\textsuperscript{\textdaggerdbl}}} & \exCell{exBar}{0.825}{82.5} & \exCell{exOurs}{0.405}{40.5} \\
\noalign{{\color{exHead}\hrule height\dimexpr\exRow+\aboverulesep\relax}\vskip-\dimexpr\exRow+\aboverulesep\relax}
\textbf{Range} (max\,\textminus\,min) & \exCell{exBarDeep}{0.114}{\textbf{11.4}} & \exCell{exBarDeep}{0.151}{\textbf{15.1}} & \exCell{exOursDeep}{0.418}{\textbf{41.8}} \\
\bottomrule
\end{tabularx}
\end{table}

\begin{figure*}[t]
\centering
\includegraphics[width=\textwidth]{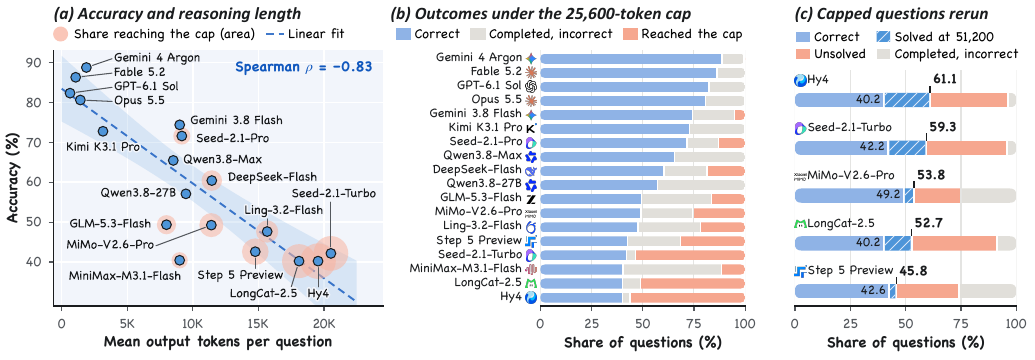}
\caption{\textbf{Reasoning length and outcomes.} (a) Accuracy against the mean number of output tokens per question, with a linear fit and its 95\% confidence band; the halo area is the share of questions that reached the cap. (b) Share of questions answered correctly, answered incorrectly, and left unanswered because the response reached the cap. Models are ordered by accuracy. (c) The same shares for the five models capped on more than 25\% of the questions, after every capped question is rerun with a cap of 51,200 tokens; the numbers give accuracy before and after the rerun.}
\label{fig:cost}
\end{figure*}
\paragraph{Comparison with established benchmarks.}
\Cref{tab:existing} lists the MMMU-Pro~\citep{mmmupro2025} and CharXiv reasoning~\citep{charxiv2024} scores published for nine of these models. They span 11.4 points on MMMU-Pro and 15.1 points on CharXiv, against 41.8 points on \richdoc (40.1 among the eight models with a CharXiv score). Seed-2.1-Pro and Seed-2.1-Turbo differ by 1.5 and 2.9 points on the two established benchmarks and by 29.4 points here.

\subsection{Analysis}
\label{sec:findings}
\paragraph{Number of hops.}
\label{sec:hops}
Short chains are within reach of the leaders: three models answer 90.3\% to 96.8\% of the questions with at most three hops. With ten or more hops every model is less accurate (\cref{tab:dg_main}), by 9.3 points (Fable 5.2) to 41.9 points (Qwen3.8-27B). Under a constant success rate per hop (\cref{sec:per_hop}), the fitted rates range from 0.885 (LongCat-2.5) to 0.989 (Fable 5.2), and compounding turns this gap of 0.10 per hop into 0.90 against 0.29 over ten hops. Chain length also reorders the leaders: GPT-6.1 Sol ranks first with at most three hops (96.8\%) and third with ten or more (71.0\%), where Fable 5.2 leads (81.0\%).

\begin{figure*}[t]
\centering
\includegraphics[width=\textwidth]{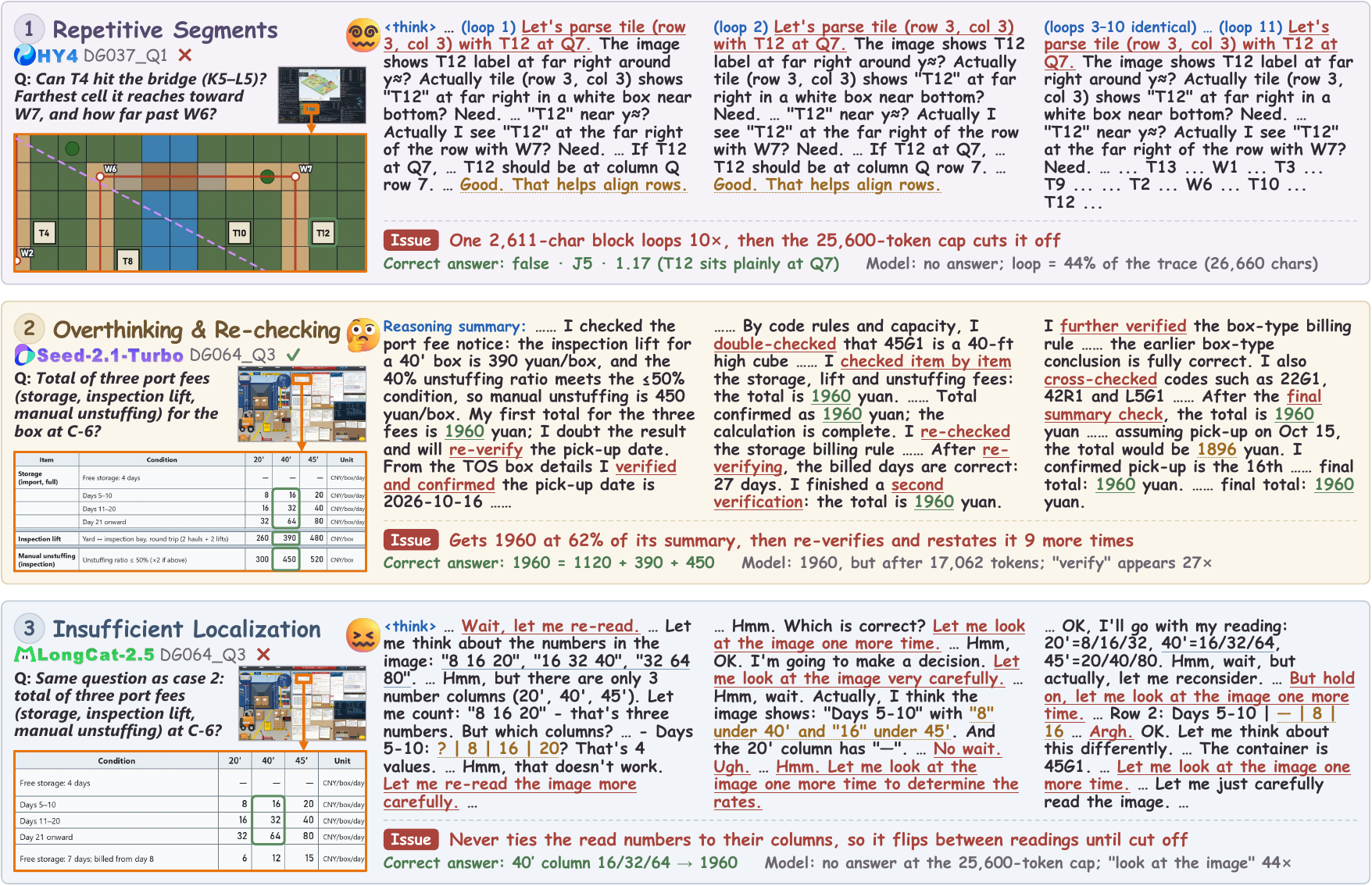}
\caption{\textbf{Patterns in long reasoning traces.} (1) Hy4 repeats one block of 2,611 characters ten times until the cap ends the response. (2) Seed-2.1-Turbo reaches the correct total at 62\% of its summary, then verifies and restates it nine more times. (3) LongCat-2.5 does not tie the numbers it reads to their columns and alternates between readings until the cap.}
\label{fig:long_cases}
\end{figure*}
\paragraph{Output tokens.}
\label{sec:reasoning_cost}
\label{sec:budget_completion}
Across the 18 models, the more accurate models also reason more efficiently: accuracy is negatively correlated with the mean number of output tokens per question (Spearman $\rho=-0.83$; \cref{fig:cost}a). The four most accurate models produce between 638 (GPT-6.1 Sol) and 1,883 (Gemini 4 Argon) output tokens per question, whereas Hy4, LongCat-2.5, and Seed-2.1-Turbo produce more than 18,000 and reach the cap on 51\% to 56\% of the questions. Token efficiency is also found to vary widely among models on text reasoning and coding~\citep{ockbench2025}.

\textit{Two kinds of failure.} \Cref{fig:cost}b separates the questions a model answers incorrectly from those on which it reaches the cap. For Hy4, Seed-2.1-Turbo, and LongCat-2.5, reaching the cap accounts for 86\% to 94\% of the errors. MiniMax-M3.1-Flash has nearly the same overall accuracy as these three, completes 88\% of the questions, and answers 46\% of the completed ones correctly.

\textit{What long traces contain.} In the three traces of \cref{fig:long_cases}, Hy4 repeats one block ten times until the cap ends the response, Seed-2.1-Turbo restates a correct total nine more times, and LongCat-2.5 alternates between two readings of a fee table until the cap; such repetition loops are also reported in prior work~\citep{pipis2026loop,duan2026circular}.

\textit{Larger budgets.} For the five models that reach the cap on more than 25\% of the questions, we reran every capped question with a cap of 51,200 tokens (\cref{fig:cost}c, \cref{tab:dg_cap_rerun}). Hy4, Seed-2.1-Turbo, and LongCat-2.5 then answer 37\%, 32\%, and 24\% of these questions correctly, and their overall accuracy rises from 40.2\%, 42.2\%, and 40.2\% to 61.1\%, 59.3\%, and 52.7\%. The cap thus accounts for 12 to 21 points of their deficit in \cref{tab:dg_main}: on these questions the models reach the correct answer once given more tokens. We conjecture that post-training contributes to this deficit, since reinforcement learning with verifiable rewards is reported to raise the efficiency with which a model samples correct solutions, without eliciting reasoning patterns beyond those of its base model~\citep{yue2025rlvr}. At twice the budget, 63\% to 76\% of the rerun questions remain unsolved, and the three models stay 28 to 36 points below Gemini 4 Argon.

\paragraph{Tool access.}
\label{sec:tools}
In the tool setting, a model works in a coding agent, Claude Code for the Claude models and Codex for the others, and can run code to crop, rescale, and view page regions; the cap covers all rounds (\cref{sec:tool_settings}). On all 932 questions, tool access raises Fable 5.2 from 86.27\% to 88.73\%, GPT-6.1 Sol from 82.30\% to 85.62\%, and Opus 5.5 from 80.58\% to 85.19\% (\cref{tab:dg_tools_two}), which removes 18\% to 24\% of their errors; 11\% to 15\% remain wrong. On the 93-question subset of \cref{tab:dg_tools}, nine of the 18 models improve with tools and eight decline; Ling-3.2-Flash and Step 5 Preview, which decline most, reach the cap on 62\% and 68\% of these questions. Some losses come from the answer format: after several tool rounds, models add notes to the final answer or write invalid JSON, which is scored as incorrect even when the values are right.

\RenewEnvironmentCopy{figure*}{arxivfigurestar}
\makeatletter\let\@iinput\arxiv@iinput\makeatother
\setcounter{dbltopnumber}{2}
\section{Conclusion and Limitations}
\label{sec:conclusion}

\richdoc renders rich documents from source code, which keeps reference answers exact while pages become dense and reasoning chains long. Eighteen frontier models score between 40.2\% and 88.7\%, and none exceeds 81\% on questions with ten or more hops. Accuracy falls as evidence chains lengthen, and the gap between models widens. More accurate models also reason more efficiently, and several exhaust the budget before answering. On all questions, tool access removes about a fifth of the errors of Fable 5.2, GPT-6.1 Sol, and Opus 5.5, which still miss 11\% to 15\%.

\paragraph{Limitations.}
Generated documents cover a bounded range of layouts and tasks, and conclusions about real documents need external validation. Reference answers are exact with respect to the source, and their visual support is checked on a 10\% sample (\cref{sec:quality}). The shared cap of 25,600 output tokens lowers the scores of models that reason at length, by 12 to 21 points for three of them. Tool runs use two agent environments, and tiling differs across APIs.

\section*{LLM Usage Statement}
\label{sec:llm_statement}
LLM-based coding agents are part of the method: they generate the documents and questions of \richdoc, as described in \cref{sec:construction}. The agents run mainly on Claude Opus 5.5 and produce the fact ledgers, the document source code, the questions, and the solution programs. The evaluated systems are LLMs, and the tool setting runs them inside Claude Code and Codex (\cref{sec:tools}). Scoring is done by a program, and no LLM takes part in it. In the error analysis (\cref{sec:benchmark_errors}), we mainly used GPT-6 Astra and GPT-6.1 Sol to classify incorrect responses. For the manuscript, we used Claude Code and Codex, mainly with Claude Opus 5.5, Claude Fable 5.2, GPT-6 Astra, and GPT-6.1 Sol, to draft and edit text, to write the scripts that produce the tables and plots, and to look up and check related work. The authors reviewed all content and take responsibility for it.

{\small
\bibliographystyle{ieeenat_fullname}
\bibliography{references}
}
\clearpage
\appendix
\definecolor{dgHead}{HTML}{E4EAF3}
\definecolor{dgGood}{HTML}{008080}
\definecolor{dgBad}{HTML}{D9480F}
\newlength{\suppRow}
\newlength{\suppTintH}
\newcommand{\suppTable}{%
  \setlength{\suppRow}{\dimexpr\arraystretch\dimexpr\ht\strutbox+\dp\strutbox\relax\relax}%
  \renewcommand{\modelicon}[1]{\smash{\raisebox{-1.6pt}{\includegraphics[width=9.2pt,height=9.2pt,keepaspectratio]{model_icons/##1}}}\hspace{4pt}}}
\newcommand{\suppTint}[4]{\noalign{\setlength{\suppTintH}{\dimexpr#2\suppRow+#3\aboverulesep+#3\belowrulesep+#4\cmidrulewidth\relax}%
  \vskip-\belowrulesep{\color{#1}\hrule height\suppTintH}\vskip-\dimexpr\suppTintH-\belowrulesep\relax}}
\newcommand{\suppHead}[3]{\suppTint{dgHead}{#1}{#2}{#3}}
\newcommand{\suppBand}{\noalign{{\color{tblBand}\hrule height\suppRow}\vskip-\suppRow}}
\newcommand{\suppUp}[1]{\textcolor{dgGood}{$\uparrow$#1}}
\newcommand{\suppDown}[1]{\textcolor{dgBad}{$\downarrow$#1}}
\newcommand{\backtocontents}{\par\vspace{2pt}{\centering\footnotesize\hyperref[sec:supp_contents]{$\uparrow$\,Back to Contents}\par}}
\renewcommand{\textfraction}{0.1}%
\renewcommand{\topfraction}{0.8}
\renewcommand{\dbltopfraction}{0.8}
\makeatletter
\newcommand{\casegroup}[1]{\par\vspace{3pt}\noindent\textbf{#1}\par\nobreak\vspace{0.5pt}\nobreak}
\newcommand{\caseline}[2]{\@dottedtocline{1}{0.4em}{3.4em}{\numberline{Fig.~\ref*{#1}}\hyperref[#1]{#2}}{\hyperref[#1]{\pageref*{#1}}}}
\makeatother
\newcommand{\backtocases}{\par\vspace{2pt}{\centering\footnotesize\hyperref[sec:case_list]{$\uparrow$\,Back to List of Case Studies}\par}}
\definecolor{pbEdge}{HTML}{4A6A84}
\definecolor{pbTab}{HTML}{E4EAF3}
\colorlet{pbZh}{tblOurs}
\definecolor{pbEn}{HTML}{EEF3F9}
\newsavebox{\pbTitleBox}
\newsavebox{\pbZhBox}
\newsavebox{\pbEnBox}
\newlength{\pbW}
\newlength{\pbTabW}
\newlength{\pbZhH}
\newlength{\pbEnH}
\newlength{\pbH}
\newcommand{\pbIcon}{\tikz[baseline=-2.7pt,x=1pt,y=1pt]{%
  \fill[dgInk] (0,0) circle (4.6);
  \fill[white,rounded corners=0.9] (-2.7,-1.4) rectangle (2.7,2.1);
  \fill[white] (-1.6,-1.2) -- (-2.3,-2.9) -- (-0.2,-1.2) -- cycle;
  \foreach \x in {-1.3,0,1.3} \fill[dgInk] (\x,0.35) circle (0.42);}}
\newcommand{\promptbox}[3]{\par\smallskip\noindent
  \setlength{\pbW}{\dimexpr\linewidth-11.2pt\relax}%
  \sbox{\pbTitleBox}{\pbIcon\hspace{3.4pt}{\small\bfseries\color{dgInk}#1}}%
  \sbox{\pbZhBox}{\parbox{\pbW}{\small\strut\begin{CJK}{UTF8}{gbsn}#2\end{CJK}\strut}}%
  \sbox{\pbEnBox}{\parbox{\pbW}{\small\color{expMuted}\itshape\strut#3\strut}}%
  \setlength{\pbTabW}{\dimexpr\wd\pbTitleBox+8.6pt\relax}%
  \setlength{\pbZhH}{\dimexpr\ht\pbZhBox+\dp\pbZhBox+3.2pt\relax}%
  \setlength{\pbEnH}{\dimexpr\ht\pbEnBox+\dp\pbEnBox+3.2pt\relax}%
  \setlength{\pbH}{\dimexpr13.6pt+\pbZhH+2pt+\pbEnH+2.2pt\relax}%
  \begin{tikzpicture}[x=1pt,y=1pt]
    \useasboundingbox (0,0) rectangle (\linewidth,-\pbH);
    \draw[pbEdge,line width=0.65pt,rounded corners=4pt] (0.33pt,-5.8pt) rectangle (\linewidth-0.33pt,-\pbH+0.33pt);
    \fill[pbZh,rounded corners=2.4pt] (2.4pt,-13.6pt) rectangle (\linewidth-2.4pt,-13.6pt-\pbZhH);
    \fill[pbEn,rounded corners=2.4pt] (2.4pt,-15.6pt-\pbZhH) rectangle (\linewidth-2.4pt,-15.6pt-\pbZhH-\pbEnH);
    \draw[pbEdge,fill=pbTab,line width=0.55pt,rounded corners=3pt] (9pt,-0.3pt) rectangle (9pt+\pbTabW,-11.3pt);
    \node[anchor=west,inner sep=0pt] at (12.6pt,-5.8pt) {\usebox{\pbTitleBox}};
    \node[anchor=north west,inner sep=0pt] at (5.6pt,-15.6pt) {\usebox{\pbZhBox}};
    \node[anchor=north west,inner sep=0pt] at (5.6pt,-17.6pt-\pbZhH) {\usebox{\pbEnBox}};
  \end{tikzpicture}\par\smallskip}

\twocolumn[{%
\centering\Large\textbf{\thetitle}\\[0.5em]Appendix\par\vspace{1.2em}}]
\section*{Contents}
\phantomsection\label{sec:supp_contents}
\begingroup
\hypersetup{linkcolor=black}
\small
\newcommand{\tocsec}[2]{\par\vspace{4pt}\noindent\hyperref[#1]{\makebox[1.5em][l]{\textbf{\ref*{#1}}}\textbf{#2}}\hfill\textbf{\pageref*{#1}}\par}
\newcommand{\tocsub}[2]{\par\vspace{1pt}\noindent\hspace*{1.5em}\hyperref[#1]{\makebox[2.2em][l]{\ref*{#1}}#2}\nobreak
  \leaders\hbox to 0.8em{\hss.\hss}\hfill\nobreak\hbox to 1.4em{\hss\pageref*{#1}}\par}
\newcommand{\tocpar}[2]{\par\vspace{1pt}\noindent\hspace*{1.5em}\hyperref[#1]{#2}\nobreak
  \leaders\hbox to 0.8em{\hss.\hss}\hfill\nobreak\hbox to 1.4em{\hss\pageref*{#1}}\par}
\newcommand{\tocfig}[2]{\par\vspace{1pt}\noindent\hspace*{1.5em}\hyperref[#1]{\makebox[3.4em][l]{Fig.~\ref*{#1}}#2}\nobreak
  \leaders\hbox to 0.8em{\hss.\hss}\hfill\nobreak\hbox to 1.4em{\hss\pageref*{#1}}\par}
\tocsec{sec:docgallery_records}{Evaluation Setup and Additional Results}
\tocsub{sec:benchmark_errors}{Error Analysis}
\tocsub{sec:appendix_more_results}{Further Results}
\tocsec{sec:appendix_data}{Data Statistics and Format}
\tocsub{sec:appendix_stats}{\richdoc Statistics}
\tocsub{sec:evidence-footprint}{Image and Evidence Statistics}
\tocsub{sec:appendix_records}{Record Format and Languages}
\ifdefined\arxivversion\else\tocsec{sec:appendix_archive}{Contents of the Archive}\fi
\tocsec{sec:appendix_cases}{Case Studies}
\tocpar{sec:case_list}{List of case studies}
\tocpar{fig:ex1}{Questions and their reasoning chains}
\tocpar{fig:case1}{Model answers by document domain}
\tocpar{fig:case23}{Representative successes}
\tocpar{fig:case40}{Where models disagree}
\tocpar{fig:case50}{Shared failures}
\par\endgroup

\suppressfloats[t]%
\section{Evaluation Setup and Additional Results}
\label{sec:docgallery_records}
\makeatletter
\let\suppSecLabel\@currentlabel
\let\suppSecCref\cref@currentlabel
\newcommand{\Alabel}[1]{\begingroup\phantomsection\let\@currentlabel\suppSecLabel\let\cref@currentlabel\suppSecCref\def\@currentcounter{section}\label{#1}\endgroup}
\makeatother

\begin{table}[t]
\centering
\expsetup
\caption{\textbf{Inference settings of the main run.} Thinking is enabled for every model. Effort is the reasoning-effort level; a dash marks an API without effort levels. Temperature is 0 where the API accepts the setting. \textsuperscript{a}Fixed by the API. \textsuperscript{b}0 was requested; the visual thinking mode applies 0.6. \textsuperscript{c}Mapped from the thinking budget. \textsuperscript{d}Default of the model template.}
\label{tab:dg_settings}
\footnotesize\suppTable
\setlength{\tabcolsep}{2pt}
\begin{tabular*}{\columnwidth}{@{}l@{\extracolsep{\fill}}ccc@{}}
\toprule
\suppHead{1}{1}{0}
\textbf{Model} & \textbf{Thinking} & \textbf{Effort} & \textbf{Temperature} \\
\midrule
\mbox{\modelicon{gemini.pdf}\textcolor{black}{Gemini 4 Argon}} & on & high & 1\rlap{\textsuperscript{a}} \\
\suppBand
\mbox{\modelicon{claude.pdf}\textcolor{black}{Claude Fable 5.2}} & on, adaptive & high & 1\rlap{\textsuperscript{a}} \\
\mbox{\modelicon{openai.pdf}\textcolor{black}{GPT-6.1 Sol}} & on & high & 1\rlap{\textsuperscript{a}} \\
\suppBand
\mbox{\modelicon{claude.pdf}\textcolor{black}{Claude Opus 5.5}} & on, adaptive & high & 1\rlap{\textsuperscript{a}} \\
\mbox{\modelicon{gemini.pdf}\textcolor{black}{Gemini 3.8 Flash}} & on & high & 1\rlap{\textsuperscript{a}} \\
\suppBand
\mbox{\modelicon{kimi.pdf}\textcolor{black}{Kimi K3.1 Pro}} & on & high & 1\rlap{\textsuperscript{a}} \\
\mbox{\modelicon{doubao.pdf}\textcolor{black}{Seed-2.1-Pro}} & on & high & 0 \\
\suppBand
\mbox{\modelicon{qwen.pdf}\textcolor{black}{Qwen3.8-Max}} & on & xhigh\rlap{\textsuperscript{c}} & 0.6\rlap{\textsuperscript{b}} \\
\mbox{\modelicon{deepseek.pdf}\textcolor{black}{DeepSeek-Flash}} & on & high & 1\rlap{\textsuperscript{a}} \\
\suppBand
\mbox{\modelicon{qwen.pdf}\textcolor{black}{Qwen3.8-27B}} & on & xhigh\rlap{\textsuperscript{d}} & 0 \\
\mbox{\modelicon{zai.pdf}\textcolor{black}{GLM-5.3-Flash}} & on & high & 0 \\
\suppBand
\mbox{\modelicon{mimo.pdf}\textcolor{black}{MiMo-V2.6-Pro}} & on & \dgMiss & 1\rlap{\textsuperscript{a}} \\
\mbox{\modelicon{ling.pdf}\textcolor{black}{Ling-3.2-Flash}} & on & \dgMiss & 0 \\
\suppBand
\mbox{\modelicon{stepfun.pdf}\textcolor{black}{Step 5 Preview}} & on & high & 0 \\
\mbox{\modelicon{doubao.pdf}\textcolor{black}{Seed-2.1-Turbo}} & on & high & 0 \\
\suppBand
\mbox{\modelicon{minimax.pdf}\textcolor{black}{MiniMax-M3.1-Flash}} & on & high & 1\rlap{\textsuperscript{a}} \\
\mbox{\modelicon{longcat.pdf}\textcolor{black}{LongCat-2.5}} & on & high & 1\rlap{\textsuperscript{a}} \\
\suppBand
\mbox{\modelicon{hunyuan.pdf}\textcolor{black}{Tencent Hy4}} & on & high & 0 \\
\bottomrule
\end{tabular*}
\end{table}
\begin{table*}[t]
\centering
\expsetup
\caption{\textbf{Accuracy (\%) by content category} on the 932 questions, without tools. Question counts are in parentheses. \textbf{Best} and \underline{second best} in each column.}
\label{tab:dg_domains}
\setlength{\tabcolsep}{2pt}\footnotesize\suppTable
\begin{tabular*}{\textwidth}{@{}l@{\extracolsep{\fill}}rrrrrrrrrrrr@{}}
\toprule
\suppHead{2}{1}{0}
\textbf{Model} & \textbf{All} & \textbf{History} & \textbf{Legal} & \textbf{Transport} & \textbf{Education} & \textbf{Research} & \textbf{Engineering} & \textbf{Finance} & \textbf{Operations} & \textbf{Services} & \textbf{Health} & \textbf{Other} \\
 & {\scriptsize\textcolor{expMuted}{(932)}} & {\scriptsize\textcolor{expMuted}{(121)}} & {\scriptsize\textcolor{expMuted}{(52)}} & {\scriptsize\textcolor{expMuted}{(158)}} & {\scriptsize\textcolor{expMuted}{(62)}} & {\scriptsize\textcolor{expMuted}{(68)}} & {\scriptsize\textcolor{expMuted}{(117)}} & {\scriptsize\textcolor{expMuted}{(40)}} & {\scriptsize\textcolor{expMuted}{(180)}} & {\scriptsize\textcolor{expMuted}{(54)}} & {\scriptsize\textcolor{expMuted}{(37)}} & {\scriptsize\textcolor{expMuted}{(43)}} \\
\midrule
\mbox{\modelicon{gemini.pdf}\textcolor{black}{Gemini 4 Argon}} & 88.7 & \underline{83.5} & \textbf{100.0} & \underline{84.8} & 88.7 & \underline{91.0} & \textbf{87.2} & \textbf{90.0} & \textbf{90.6} & \underline{92.6} & \textbf{94.6} & \underline{86.0} \\
\suppBand
\mbox{\modelicon{claude.pdf}\textcolor{black}{Claude Fable 5.2}} & 86.3 & \textbf{85.1} & \underline{92.3} & \textbf{85.4} & \textbf{91.9} & \textbf{91.2} & 80.3 & 77.5 & \underline{86.7} & \textbf{96.3} & 78.4 & \underline{86.0} \\
\mbox{\modelicon{openai.pdf}\textcolor{black}{GPT-6.1 Sol}} & 82.3 & 69.4 & 80.8 & 76.6 & \underline{90.3} & \textbf{91.2} & \underline{83.8} & \underline{85.0} & 81.7 & 90.7 & \textbf{94.6} & \textbf{90.7} \\
\suppBand
\mbox{\modelicon{claude.pdf}\textcolor{black}{Claude Opus 5.5}} & 80.6 & 72.7 & 84.6 & 73.4 & 85.5 & \textbf{91.2} & \underline{83.8} & \underline{85.0} & 80.6 & 85.2 & \underline{83.8} & 79.1 \\
\mbox{\modelicon{gemini.pdf}\textcolor{black}{Gemini 3.8 Flash}} & 74.4 & 64.5 & 84.6 & 65.8 & 67.7 & 89.7 & 81.2 & 70.0 & 78.9 & 77.8 & 81.1 & 62.8 \\
\suppBand
\mbox{\modelicon{kimi.pdf}\textcolor{black}{Kimi K3.1 Pro}} & 72.7 & 63.6 & 75.0 & 61.4 & 74.2 & 85.3 & 79.5 & 72.5 & 76.1 & 79.6 & 78.4 & 69.8 \\
\mbox{\modelicon{doubao.pdf}\textcolor{black}{Seed-2.1-Pro}} & 71.6 & 56.2 & 84.6 & 60.8 & 67.7 & 83.8 & 82.9 & 70.0 & 78.9 & 81.5 & 70.3 & 53.5 \\
\suppBand
\mbox{\modelicon{qwen.pdf}\textcolor{black}{Qwen3.8-Max}} & 65.5 & 47.1 & 71.2 & 57.6 & 61.3 & 80.9 & 72.6 & 72.5 & 70.6 & 75.9 & 75.7 & 51.2 \\
\mbox{\modelicon{deepseek.pdf}\textcolor{black}{DeepSeek-Flash}} & 60.4 & 41.3 & 73.1 & 43.7 & 54.8 & 79.4 & 73.5 & 60.0 & 67.2 & 72.2 & 78.4 & 44.2 \\
\suppBand
\mbox{\modelicon{qwen.pdf}\textcolor{black}{Qwen3.8-27B}} & 57.1 & 36.4 & 63.5 & 48.1 & 59.7 & 75.0 & 68.4 & 52.5 & 62.8 & 55.6 & 73.0 & 46.5 \\
\mbox{\modelicon{zai.pdf}\textcolor{black}{GLM-5.3-Flash}} & 49.4 & 30.6 & 53.8 & 34.2 & 45.2 & 67.6 & 64.1 & 37.5 & 57.8 & 57.4 & 62.2 & 44.2 \\
\suppBand
\mbox{\modelicon{mimo.pdf}\textcolor{black}{MiMo-V2.6-Pro}} & 49.2 & 38.0 & 59.6 & 32.3 & 37.1 & 72.1 & 64.1 & 50.0 & 50.0 & 59.3 & 73.0 & 34.9 \\
\mbox{\modelicon{ling.pdf}\textcolor{black}{Ling-3.2-Flash}} & 47.6 & 25.6 & 57.7 & 31.0 & 43.5 & 77.9 & 52.1 & 57.5 & 51.7 & 53.7 & 75.7 & 46.5 \\
\suppBand
\mbox{\modelicon{stepfun.pdf}\textcolor{black}{Step 5 Preview}} & 42.6 & 32.2 & 53.8 & 30.4 & 45.2 & 54.4 & 51.3 & 47.5 & 41.7 & 57.4 & 56.8 & 25.6 \\
\mbox{\modelicon{doubao.pdf}\textcolor{black}{Seed-2.1-Turbo}} & 42.2 & 26.4 & 44.2 & 29.1 & 35.5 & 60.3 & 59.0 & 47.5 & 41.7 & 51.9 & 70.3 & 27.9 \\
\suppBand
\mbox{\modelicon{minimax.pdf}\textcolor{black}{MiniMax-M3.1-Flash}} & 40.5 & 22.3 & 46.2 & 30.4 & 46.8 & 61.8 & 48.7 & 37.5 & 41.1 & 40.7 & 62.2 & 37.2 \\
\mbox{\modelicon{longcat.pdf}\textcolor{black}{LongCat-2.5}} & 40.2 & 28.9 & 53.8 & 28.5 & 48.4 & 66.2 & 52.1 & 37.5 & 38.9 & 33.3 & 54.1 & 18.6 \\
\suppBand
\mbox{\modelicon{hunyuan.pdf}\textcolor{black}{Tencent Hy4}} & 40.2 & 33.1 & 53.8 & 29.1 & 40.3 & 54.4 & 53.0 & 50.0 & 36.1 & 35.2 & 59.5 & 25.6 \\
\midrule
\textit{Mean over models} & 60.6 & 47.6 & 68.5 & 50.1 & 60.2 & 76.3 & 68.8 & 61.1 & 62.9 & 66.5 & 73.4 & 51.7 \\
\bottomrule
\end{tabular*}
\end{table*}
\begin{table}[t]
\expsetup
\caption{\textbf{Messages of the runs without tools}, as sent, each followed by our English translation. The user message continues with the answer protocol and the question.}
\label{tab:dg_prompts}
\promptbox{System message}{请独立完成图文题，在预算内完成思考并输出题目要求的最终JSON答案。}{Solve the question about the image on your own; finish your reasoning within the budget and output the final JSON answer that the question requires.}
\promptbox{User message, first part}{尽可能在24576个推理token以内收束，为最终答案预留至少1024 token。接近预算时立即完成作答，不能只输出推理。若有多图，第一张为整图预览，其余为按行优先顺序（从上到下逐行，每行从左到右）覆盖全图的重叠分块。}{Try to conclude your reasoning within 24,576 reasoning tokens and reserve at least 1,024 tokens for the final answer. When you approach the budget, finish answering at once; do not output only reasoning. If there are several images, the first is a preview of the whole page and the others are overlapping tiles that cover the whole page in row-major order (row by row from top to bottom, each row from left to right).}
\end{table}
\begin{table}[t]
\centering
\expsetup
\caption{\textbf{Capped questions rerun with a cap of 51,200 output tokens.} The rerun covers the five models that reached the 25,600-token cap on more than 25\% of the questions; Capped is the number of these questions. Accuracy (\%) is over the 932 questions, before and after the rerun results replace the capped ones.}
\label{tab:dg_cap_rerun}
\footnotesize\suppTable
\setlength{\tabcolsep}{1.5pt}
\begin{tabular*}{\columnwidth}{@{}l@{\extracolsep{\fill}}cccccc@{}}
\toprule
\suppHead{2}{2}{1}
& & \multicolumn{2}{c}{\textbf{Rerun at 51,200}} & \multicolumn{3}{c}{\textbf{Accuracy (\%)}} \\
\cmidrule(lr){3-4}\cmidrule(l){5-7}
\textbf{Model} & \textbf{Capped} & \textbf{Correct\,/\,$\boldsymbol{n}$} & \textbf{\%} & \textbf{25,600} & \textbf{51,200} & $\boldsymbol{\Delta}$ \\
\midrule
\mbox{\modelicon{hunyuan.pdf}\textcolor{black}{Tencent Hy4}} & 523 & 194/523 & 37.1 & 40.24 & 61.05 & \textcolor{dgGood}{$\uparrow$20.82} \\
\suppBand
\mbox{\modelicon{doubao.pdf}\textcolor{black}{Seed-2.1-Turbo}} & 498 & 160/498 & 32.1 & 42.17 & 59.33 & \textcolor{dgGood}{$\uparrow$17.17} \\
\mbox{\modelicon{longcat.pdf}\textcolor{black}{LongCat-2.5}} & 476 & 116/476 & 24.4 & 40.24 & 52.68 & \textcolor{dgGood}{$\uparrow$12.45} \\
\suppBand
\mbox{\modelicon{stepfun.pdf}\textcolor{black}{Step 5 Preview}} & 293 & 30/293 & 10.2 & 42.60 & 45.82 & \textcolor{dgGood}{$\uparrow$3.22} \\
\mbox{\modelicon{mimo.pdf}\textcolor{black}{MiMo-V2.6-Pro}} & 238 & 42/238 & 17.6 & 49.25 & 53.76 & \textcolor{dgGood}{$\uparrow$4.51} \\
\bottomrule
\end{tabular*}
\end{table}
\begin{table}[t]
\expsetup
\caption{\textbf{Paragraph added to the user message in the Codex runs}, as sent, followed by our English translation.}
\label{tab:dg_codex_prompt}
\promptbox{Added to the user message in the Codex runs}{工具环境离线，题图位于 /input，工作目录为 /work。可用 Python 3 标准库和 Pillow，无独立OCR，不安装或下载软件。只可读取本题收到的图片及自己创建的文件。每题最多24次成功工具调用，失败不计；用尽后关闭工具，仅有一次终答机会。}{The tool environment is offline. The page image is in /input and the working directory is /work. The Python 3 standard library and Pillow are available; there is no separate OCR, and no software may be installed or downloaded. Only the images received for this question and files you create may be read. At most 24 successful tool calls are allowed per question; failed calls do not count. When they are used up, the tools are closed and there is a single chance to give the final answer.}
\end{table}
\begin{table}[t]
\centering
\expsetup
\caption{\textbf{Human solvers on a 93-question sample}, 10\% of each hop range. Number of correct answers of three graduate students from different fields, whose familiarity with the subject matter of the sampled questions is high, medium, and low. Blind: from the image and the question alone. Evid.: after the solver revises the answers with the evidence regions of each question marked, without the reference answer. Minutes is the mean time per question in the blind pass.}
\label{tab:dg_human}
\footnotesize\suppTable
\setlength{\tabcolsep}{1.5pt}
\begin{tabular*}{\columnwidth}{@{}l@{\extracolsep{\fill}}cccccccc@{}}
\toprule
\suppHead{2}{2}{1}
& & \multicolumn{2}{c}{\textbf{High}} & \multicolumn{2}{c}{\textbf{Medium}} & \multicolumn{2}{c}{\textbf{Low}} & \\
\cmidrule(lr){3-4}\cmidrule(lr){5-6}\cmidrule(lr){7-8}
\textbf{Hops} & $\boldsymbol{n}$ & Blind & Evid. & Blind & Evid. & Blind & Evid. & \textbf{Minutes} \\
\midrule
1--3 & 9 & 8 & 9 & 7 & 7 & 6 & 7 & 10.7 \\
\suppBand
4--6 & 41 & 37 & 39 & 32 & 36 & 30 & 35 & 20.1 \\
7--9 & 33 & 27 & 30 & 25 & 27 & 20 & 25 & 24.6 \\
\suppBand
10+ & 10 & 7 & 8 & 5 & 7 & 3 & 6 & 31.2 \\
\midrule
All & 93 & 79 & 86 & 69 & 77 & 59 & 73 & 22.0 \\
\suppBand
Acc.\,(\%) &  & 84.95 & 92.47 & 74.19 & 82.80 & 63.44 & 78.49 &  \\
\bottomrule
\end{tabular*}
\end{table}

\begin{table}[t]
\centering
\expsetup
\caption{\textbf{Effect of tool access} on the 932 questions. Errors gives the number of incorrect answers without and with tools.}
\label{tab:dg_tools_two}
\footnotesize\suppTable
\setlength{\tabcolsep}{1.5pt}
\begin{tabular*}{\columnwidth}{@{}l@{\extracolsep{\fill}}rrrrr@{}}
\toprule
\suppHead{1}{1}{0}
\textbf{Model} & \textbf{No tools} & \textbf{Tools} & $\boldsymbol{\Delta}$ & \textbf{Errors} & \textbf{Removed} \\
\midrule
\mbox{\modelicon{claude.pdf}\textcolor{black}{Fable 5.2}} & 86.27 & 88.73 & \textcolor{dgGood}{$\uparrow$2.47} & 128\,$\rightarrow$\,105 & 18\% \\
\suppBand
\mbox{\modelicon{openai.pdf}\textcolor{black}{GPT-6.1 Sol}} & 82.30 & 85.62 & \textcolor{dgGood}{$\uparrow$3.33} & 165\,$\rightarrow$\,134 & 19\% \\
\mbox{\modelicon{claude.pdf}\textcolor{black}{Opus 5.5}} & 80.58 & 85.19 & \textcolor{dgGood}{$\uparrow$4.61} & 181\,$\rightarrow$\,138 & 24\% \\
\bottomrule
\end{tabular*}
\end{table}

\paragraph{Requests and settings.}
\phantomsection\label{par:settings}
Every question is submitted on its own, with the question text and the page image, and the answer is returned in JSON under an output schema given with the question. \Cref{tab:dg_settings} lists thinking, reasoning effort, and temperature for each model. Reasoning and the final answer share a cap of 25,600 output tokens.

\paragraph{Separate reasoning and answer budgets.}
\Alabel{sec:qwen_budget}
The API of Qwen3.8-Max and Qwen3.8-27B limits reasoning and the final answer separately, to 24,576 and 1,024 tokens, which together equal the shared cap of 25,600. A response whose reasoning reaches its limit therefore still receives an answer, and the Capped column of \cref{tab:dg_main} is zero for both models. Reasoning reaches its limit on 9 questions for Qwen3.8-Max and on 103 for Qwen3.8-27B; 1 and 16 of these are answered correctly (11.1\% and 15.5\%), against 66.0\% and 62.2\% of the other questions.

\paragraph{Image input.}
\Alabel{sec:protocol}
For each page we determine a recommended resolution: the page is inspected at several scales, the smallest size at which its small text and fine details are confirmed to be legible is taken, and its width and height are each increased by about 3\%, up to the original size. Pages are sent at the original size or downscaled in proportion, mainly as PNG, lossless WebP, or JPEG. When a page exceeds the single-image limit of a model, where the service would downscale it, it is split by a regular grid into overlapping tiles that each fit the limit. The request then carries an overview of the full page followed by the tiles in row-major order, and the prompt states this order. For each model, the visual tokens of the full page at the recommended resolution are estimated and added to the tokens of the question prompt, which gives a threshold for the input tokens of the question; the tiles and the overview are not counted again\ifdefined\arxivversion\else, and the archive lists the estimate and the threshold of every model and question\fi. The estimate of GPT-6.1 Sol is calibrated on the input tokens that its API reported. A request is accepted when the input tokens reported by the API reach this threshold; otherwise the retained resolution is raised, up to the original size. When a request body is too large for an API, the image is re-encoded losslessly or passed through the file upload or image link of the provider.

\paragraph{Prompts.}
\phantomsection\label{par:prompts}
All runs without tools use one system message, which asks the model to solve the question independently and to return the required JSON. The user message asks the model to finish its reasoning within 24,576 tokens and to reserve at least 1,024 tokens for the final answer. The user message is written in Chinese, also for the 104 questions in English. It continues with the answer protocol, then the question, its output schema, and its field conventions under the headings \begin{CJK}{UTF8}{gbsn}本题\end{CJK} (this question), \begin{CJK}{UTF8}{gbsn}本题输出模式\end{CJK} (output schema of this question), and \begin{CJK}{UTF8}{gbsn}本题字段约定\end{CJK} (field conventions of this question). The protocol has eight sections: the answer envelope; integers, decimals, and rounding; text and identifiers; booleans and empty sets; dates, times, and fractions; arrays and nested objects; a demonstration; and scoring. \Cref{tab:dg_prompts} gives the system message and the first part of the user message, each followed by our English translation.

\paragraph{Scoring.}
\phantomsection\label{par:scoring}
A deterministic program scores the final answer; no model takes part in scoring. (1) Leading and trailing spaces, tabs, and line breaks are ignored; the rest must parse as strict JSON, with an object at the top level that satisfies the output schema of the question. (2) \emph{Content}: booleans must match in type and value, numbers in exact decimal value without tolerance, strings after Unicode NFC normalization with case, spaces, and character width significant, and arrays element by element; a set must list its members in the canonical order of the protocol. (3) \emph{Format}: the answer must equal the canonical serialization of the protocol, with keys sorted by code point, no whitespace between tokens, no escaped characters other than those JSON requires, and numbers with the declared number of decimal places or in their shortest plain form. (4) A question scores 1 only when content and format are both correct. A correct value in a non-canonical form, for example in a code fence or followed by a note, scores 0 and is recorded as a format error; an answer that cannot be parsed, for example one written with single quotes, scores 0 as invalid output. (5) A question without an answer counts as incorrect. Requests that fail for technical reasons are repeated, and a question whose request cannot be completed is excluded from the denominator.

\paragraph{Runs with tools.}
\Alabel{sec:tool_settings}
A tool run takes several rounds of model calls per question and costs more time and API usage than a run without tools. All 18 models were therefore run with tools on a subset of 93 questions, drawn uniformly without replacement from the 932 questions with a fixed random seed and shared by all models; \cref{tab:dg_main} reports this subset so that every model is compared on the same questions. Fable 5.2, GPT-6.1 Sol, and Opus 5.5 were also run with tools on all 932 questions. The Codex runs use Codex 0.148.0 with one session per question in an offline environment; an instruction file in English replaces the built-in instructions of Codex, and the user message adds the paragraph of \cref{tab:dg_codex_prompt} after its first part. The model can execute commands, with Python 3, its standard library, and Pillow, to compute and to crop, rescale, or convert the page image; it can interact with a running process and view the images it produces. A question allows at most 24 successful tool calls, after which tools are disabled, and the output tokens of all rounds count toward the cap of 25,600. The runs of Fable 5.2 and Opus 5.5 use Claude Code 2.1.292 at reasoning effort high, with a new session per question in the same offline environment. The system message of the runs without tools is appended to the built-in instructions of Claude Code, and the user message is that of the runs without tools. The model has a shell and file reading; MCP servers and web search are disabled. As in the Codex runs, at most 24 successful tool calls are allowed, and the output of all rounds counts toward the cap of 25,600 tokens. The two environments thus differ in the agent, its instructions, and the available tools.

\subsection{Error Analysis}
\label{sec:benchmark_errors}
\begin{figure*}[t]
\centering
\includegraphics[width=\textwidth]{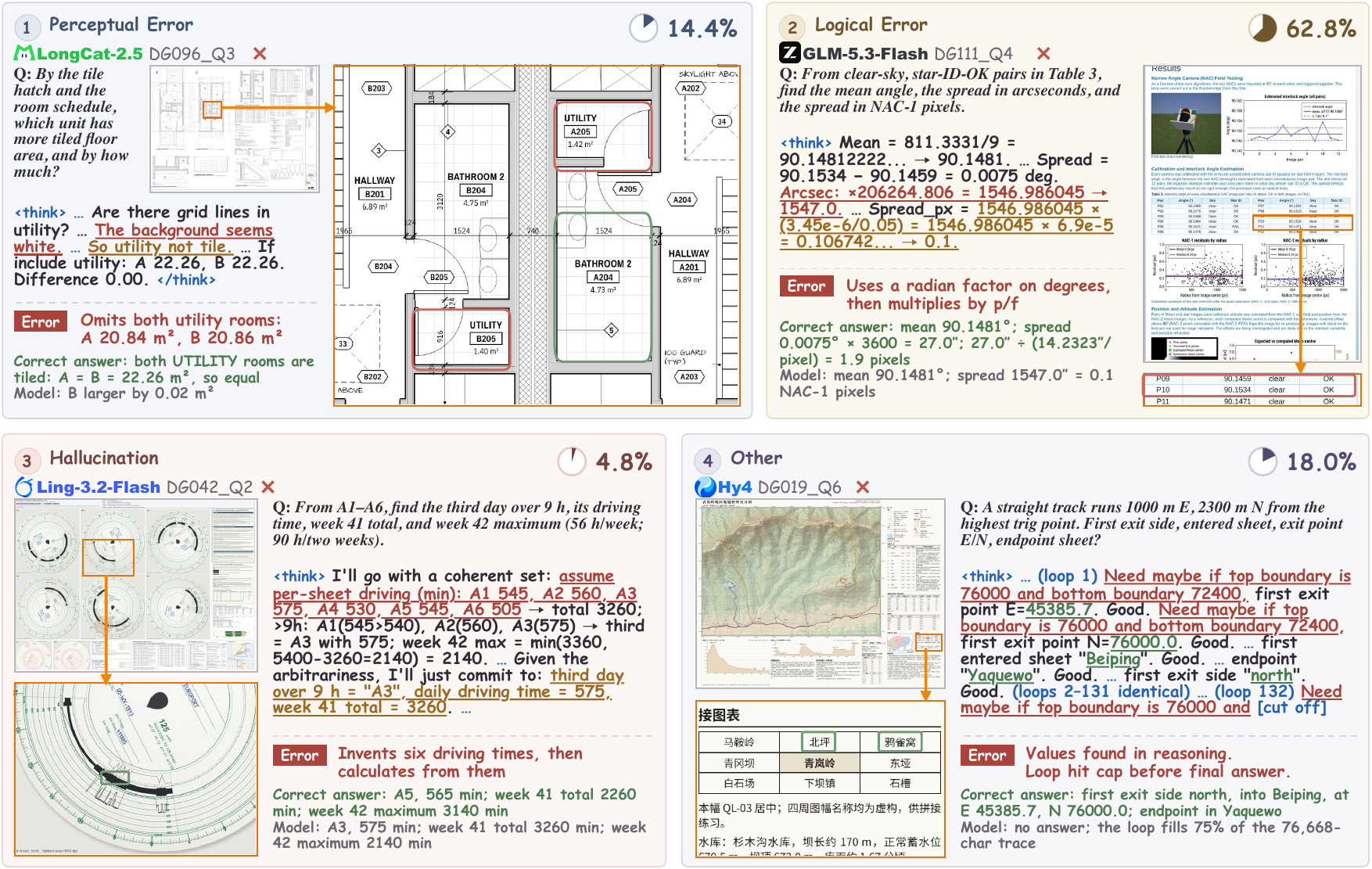}
\caption{\textbf{Four types of error.} One incorrect response of each type: the question, an excerpt of the reasoning trace with the decisive passages underlined, the error, and the reference answer above the answer of the model. The percentage at the top right of a panel is the share of its type among the 4,982 attributed responses.}
\label{fig:error_cases}
\backtocontents
\end{figure*}
\begin{figure*}[t]
\centering
\includegraphics[width=\textwidth]{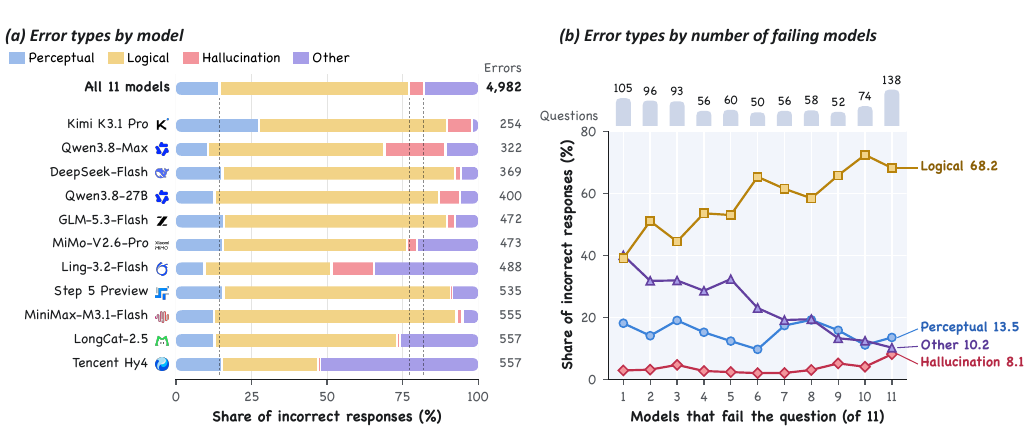}
\caption{\textbf{Error types by model and by question.} (a) Shares of the four types among the incorrect responses of each model, ordered by accuracy, with the number of these responses on the right; the dashed lines continue the split of all 4,982 responses. (b) The same shares on the questions that a given number of the 11 models answer incorrectly; the bars above give the number of such questions.}
\label{fig:error_shares}
\backtocontents
\end{figure*}

We attribute every incorrect response of the 11 models whose responses include the original reasoning trace to one of four types, which gives 4,982 responses on 838 of the 932 questions. As stated in the LLM Usage Statement of the paper, the classification was made mainly with GPT-6 Astra and GPT-6.1 Sol. Logical errors account for 3,129 of the responses (62.8\%), other errors for 896 (18.0\%), perceptual errors for 717 (14.4\%), and hallucinations for 240 (4.8\%). \Cref{fig:error_cases} shows one example of each type, and \cref{fig:error_shares} gives the counts for each model and by the number of models that fail a question.

\paragraph{Perceptual errors.}
The response misreads the page. In panel 1, LongCat-2.5 takes the tile hatch in both utility rooms for a blank floor and finds unit B larger by 0.02\,m$^2$, whereas both units have 22.26\,m$^2$ of tiled floor. The number of perceptual errors varies little across models, from 34 for Qwen3.8-Max to 85 for Hy4.

\paragraph{Logical errors.}
The values are read correctly and combined incorrectly. In panel 2, GLM-5.3-Flash converts a spread of 0.0075 degrees to arcseconds with the factor for radians and obtains 1,547.0 arcseconds instead of 27.0. Logical errors are the most frequent type for ten of the 11 models. Their number ranges from 158 for Kimi K3.1 Pro to 445 for MiniMax-M3.1-Flash, for which they make up 80.2\% of the incorrect responses.

\paragraph{Hallucinations.}
The response uses values that are not on the page. In panel 3, Ling-3.2-Flash assumes driving times for the six record sheets A1 to A6 and computes all four answers from them. Ling-3.2-Flash and Qwen3.8-Max account for 134 of the 240 hallucinations (69 and 65), and no other model has more than 28.

\paragraph{Other errors.}
The remaining failures include responses that end without an answer. In panel 4, Hy4 reaches the complete answer and then repeats one block of 435 characters 132 times until the output is cut off. Hy4, Ling-3.2-Flash, and LongCat-2.5 account for 604 of the 896 other errors, and for Hy4 this type is the most frequent (292 of 557). Most of these responses reach the cap of 25,600 tokens: \ifdefined\arxivversion for the four of the 11 models with a record of capped questions (Hy4, LongCat-2.5, Step 5 Preview, and MiMo-V2.6-Pro), 539 of the 578\else the archive lists the capped questions of four of the 11 models (Hy4, LongCat-2.5, Step 5 Preview, and MiMo-V2.6-Pro), and 539 of their 578\fi\ other errors are capped responses. The 1,530 capped responses of these four models comprise 818 logical errors, 539 other errors, 166 perceptual errors, and 7 hallucinations.

\paragraph{Agreement across models.}
Of the 932 questions, 94 are answered correctly by all 11 models and 138 by none. \Cref{fig:error_shares}(b) groups the incorrect responses by the number of models that fail the question. On the questions that one to three models fail, logical errors make up 45.7\% of the incorrect responses and other errors 33.3\%; on the 138 questions that all 11 models fail, the two shares are 68.2\% and 10.2\%. The share of perceptual errors differs little between these two groups (17.2\% and 13.5\%).

\subsection{Further Results}
\label{sec:appendix_more_results}
\paragraph{Content categories.}
\phantomsection\label{par:categories}
\Cref{tab:dg_domains} gives accuracy in each content category. The ordering of the models is similar in every content category: the Spearman correlation between the ranking within a category and the overall ranking lies between 0.88 and 0.99. Averaged over models, accuracy is lowest on historical and cultural documents (47.6\%) and on transport and geography (50.1\%), and highest on research publications (76.3\%). The last column collects 43 questions whose documents are not assigned to one of the ten domains. Among the ten domains, the four leading models are furthest ahead of the other fourteen in history and culture, transport and geography, and education (37.2 to 38.7 points on average), and closest in healthcare, research publications, and engineering (18.5 to 19.3 points; \cref{tab:dg_domains}).

\paragraph{Per-hop reliability.}
\Alabel{sec:per_hop}
A two-parameter description fits the accuracy in the four hop ranges of \cref{tab:dg_main}. Suppose a model completes each hop with probability $p$, and a factor $a$ covers failures unrelated to chain length. Accuracy on a question with $h$ hops is then $a\,p^{h}$. Fitting the four hop ranges at their midpoints, with 11 hops for the last range, gives $p$ between 0.885 (LongCat-2.5) and 0.989 (Fable 5.2), with $R^2$ between 0.81 and 0.99. GPT-6.1 Sol and Hy4 have $p=0.966$ and $p=0.894$ ($R^2=0.99$ for both). The two models differ by seven points per hop and by 49 points on questions with ten or more hops.

\begin{table*}[t]
\centering
\expsetup
\caption{\textbf{\richdoc statistics.} Left: the ten domains and their document types, as in \cref{fig:teaser}. Right: the share of the 932 questions, the number of questions, and the number of documents in each domain; Other holds the documents that are not assigned to a domain.}
\label{tab:dg_stats}
\label{tab:dataset_overview}
\includegraphics[width=\textwidth]{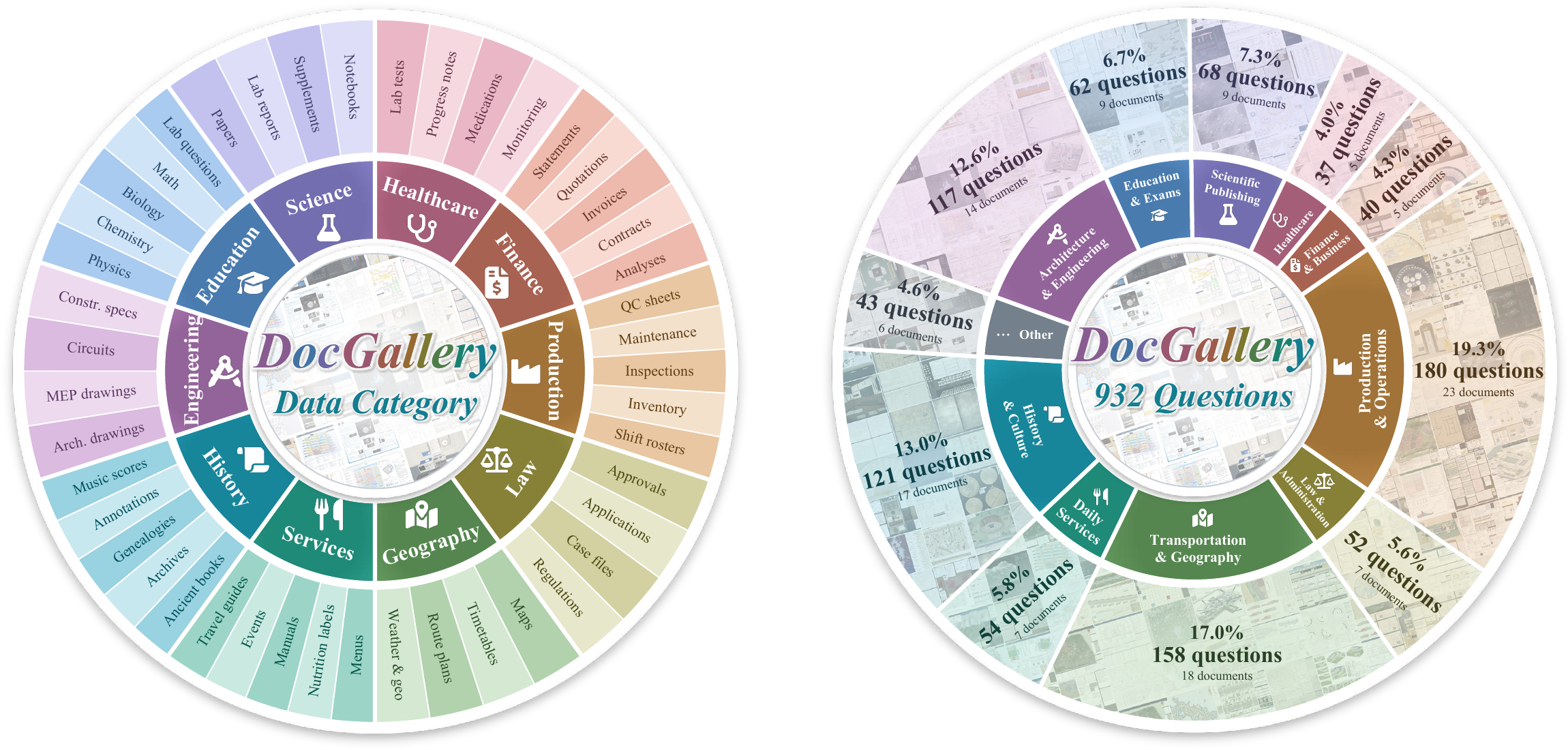}
\end{table*}

\paragraph{Tool access.}
\phantomsection\label{par:tool_results}
\Cref{tab:dg_main} reports the tool setting for all 18 models on the 93-question subset, with the mean number of output tokens per question, tool rounds included. As without tools, accuracy is negatively correlated with output tokens (Spearman $\rho=-0.86$ over the 18 models). The change in accuracy with tools is negatively correlated with the share of questions that the output budget ends in the tool run ($\rho=-0.53$ over the 16 models for which this share is recorded). Ling-3.2-Flash and Step 5 Preview, which decline by 23.7 and 33.3 points, reach the cap on 62.4\% and 67.7\% of the subset questions with tools, against 19.4\% and 31.2\% of the same questions without tools. MiMo-V2.6-Pro moves in the opposite direction, with 4.3\% against 28.0\%, and gains 4.3 points. On all 932 questions (\cref{tab:dg_tools_two}), Fable 5.2, GPT-6.1 Sol, and Opus 5.5 gain 2.47, 3.33, and 4.61 points, against changes of $+5.38$, $-4.30$, and $0.00$ points on the subset, where one question is 1.08 points. They average 1,062, 1,321, and 648 output tokens per question with tools, against 1,066, 638, and 1,424 without, and none of the three tool runs reaches the cap; for GPT-6.1 Sol, usage is recorded for 928 of the 932 questions. Tool rounds and repeated checks consume the output budget: among the questions that a model answers correctly without tools and incorrectly with tools, the budget is exhausted after successful tool calls on 12 of 14 for Hy4 and on 18 of 25 for Ling-3.2-Flash. A second source of loss is the answer format: after several tool rounds, some models add verification notes to the final answer or write the JSON with single quotes, and such answers are scored as incorrect.

\paragraph{Larger budgets.}
\phantomsection\label{par:larger_budgets}
\Cref{tab:dg_cap_rerun} lists the reruns of capped questions with a cap of 51,200 output tokens for the five models that reach the cap on more than 25\% of the questions (\cref{tab:dg_main}). Beyond the three models discussed in \cref{sec:reasoning_cost}, Step 5 Preview and MiMo-V2.6-Pro answer 10.2\% and 17.6\% of their rerun questions correctly and gain 3.2 and 4.5 points. An earlier sweep covers 93 questions, drawn uniformly from the 316 questions on which Seed-2.1-Turbo, Hy4, and LongCat-2.5 all reached the cap of 25,600 tokens. With caps of 25,600, 38,400, and 51,200 tokens, Seed-2.1-Turbo answers 1, 13, and 24 of the 93 questions correctly, Hy4 0, 18, and 20, and LongCat-2.5 0, 12, and 16. These runs keep the settings of the main run and change only the cap and the reasoning budget in the user message (37,376 or 50,176 tokens, with 1,024 reserved for the answer).\looseness=-1

\paragraph{Human solvers.}
\Alabel{sec:human_study}
\Cref{tab:dg_human} gives the results of the three graduate students of \cref{sec:human_reference} by hop range. The students come from different fields and are ordered by how well they know the subject matter of the sampled questions. The sample contains 10\% of the questions of each hop range (9, 41, 33, and 10 questions). The students first solve every question from the image and the question text alone; they may use non-AI aids such as a calculator. They then receive the evidence regions of each question, without the reference answer, and check and revise their own answers, which raises their accuracy by 7.5, 8.6, and 15.1 points. An expert with the reference solution and the hop chain of each question grades the answers and reviews the reference answers. The review found no error in the sampled questions or their reference answers. The wording of some reference solutions and hop descriptions was clarified after the review.

\section{Data Statistics and Format}
\label{sec:appendix_data}

\subsection{\richdoc Statistics}
\label{sec:appendix_stats}
\Cref{tab:dg_stats} shows the domains of \richdoc with their document types and the questions and documents of each domain. The questions have 1 to 3, 4 to 6, 7 to 9, and 10 or more hops in 93, 411, 328, and 100 cases. A question can carry several reasoning tags: its reference steps apply rules or constraints (584 questions), calculate (509), or link records (383). An image measures 7,655$\times$6,106 pixels and holds 2,267 characters on average, and 77.1\% of its recognized text lines are small, at most 1\% of the long edge of the image in height (\cref{sec:evidence-footprint}). The evidence boxes of a question, a median of 8, cover a median of 3.94\% of the image, and the smallest rectangle enclosing them covers 46.01\%.

\subsection{Image and Evidence Statistics}
\label{sec:evidence-footprint}
\begin{table}[t]
\centering
\caption{\textbf{Text size in pixels.} Median height of the recognized text lines at the native resolution of the image, share of lines under 16 pixels, and mean number of lines per image, on the images behind the small-text column of \cref{tab:related-work}. Benchmarks are ordered by median height.}
\label{tab:text_size}
\fontsize{8}{9.6}\selectfont\suppTable
\setlength{\tabcolsep}{4pt}
\begin{tabular*}{\columnwidth}{@{}l@{\extracolsep{\fill}}ccc@{}}
\toprule
\suppHead{1}{1}{0}
\textbf{Benchmark} & \textbf{Median (px)} & \textbf{$<$16\,px (\%)} & \textbf{Lines} \\
\midrule
DocHop~\citep{dochop2026} & 44 & 12.0 & 63 \\
\suppBand
DocMIDE~\citep{docmide2026} & 37 & 4.4 & 28 \\
DocVQA~\citep{docvqa2021} & 33 & 0.5 & 44 \\
\suppBand
DUDE~\citep{dude2023} & 30 & 4.6 & 65 \\
MADQA~\citep{madqa2026} & 29 & 4.0 & 89 \\
\suppBand
CoSyn~\citep{cosyn2025} & 26 & 19.4 & 25 \\
M3DocVQA~\citep{m3docvqa2025} & 24 & 1.7 & 55 \\
\suppBand
M-LongDoc~\citep{mlongdoc2025} & 23 & 7.0 & 44 \\
DocHop-QA~\citep{dochopqa2026} & 22 & 8.7 & 87 \\
\suppBand
TAT-DQA~\citep{tatdqa2022} & 22 & 8.5 & 88 \\
MMLongBench-Doc~\citep{mmlongbenchdoc2024} & 21 & 12.5 & 53 \\
\suppBand
InfographicVQA~\citep{infographicvqa2022} & 21 & 17.2 & 101 \\
DocBench~\citep{docbench2025} & 20 & 21.2 & 73 \\
\suppBand
MMDocBench~\citep{mmdocbench2026} & 20 & 35.7 & 39 \\
SynthDocBench~\citep{synthdocbench2026} & 20 & 12.4 & 42 \\
\suppBand
MMCR~\citep{mmcr2025} & 19 & 18.5 & 74 \\
CRIT~\citep{crit2026} & 18 & 41.6 & 31 \\
\suppBand
SlideVQA~\citep{slidevqa2023} & 14 & 56.5 & 18 \\
LongDocURL~\citep{longdocurl2025} & 12 & 92.6 & 56 \\
\suppBand
ChartQA~\citep{chartqa2022} & 12 & 83.5 & 32 \\
\midrule
\suppTint{tblOurs}{1}{1}{0}
\textbf{\richdoc} & 41 & 5.8 & 134 \\
\bottomrule
\end{tabular*}
\end{table}

\Cref{tab:related-work} uses all 120 hash-verified \richdoc images; a multi-panel input counts as one image. Per comparison benchmark, we sample 75--100 images for resolution and 20 for OCR (seed 20261031). DocHop-QA pages are rendered at 150 dpi. OfficeQA Pro, GDP.pdf, and Chartography are distributed behind authenticated access and were not measured; their feature cells follow the papers.

Apple Vision revision~3 reads English and simplified and traditional Chinese with a 3,000-pixel long-edge cap and no confidence filter. \richdoc averages 2,267 non-whitespace characters per image after NFC normalization, counting empty outputs as zero. Small-text share averages the per-image fraction of recognized lines at most 1\% of the image long edge in height. Nonempty samples comprise 118 \richdoc images, 19 each for DUDE and LongDocURL, 16 for CRIT, and 20 for each other benchmark.

The small-text share is relative to the page. In pixels, the text of \richdoc is as large as in the comparison benchmarks (\cref{tab:text_size}): the median recognized line is 41 pixels tall at native resolution, against 12 to 44 pixels, and 5.8\% of the lines are under 16 pixels. An image holds 134 lines on average, against 18 to 101. The height of a line is the shorter side of its box, so that vertical lines count by their width. Lines are those recognized under the 3,000-pixel cap, with boxes mapped back to the original image; text that cannot be read at that scale is not counted. At 300 dpi the mean \richdoc image is a sheet of 64.8$\times$51.7 cm, between A2 (42.0$\times$59.4 cm) and A1 (59.4$\times$84.1 cm).\looseness=-1

For each question, Span is the area of the smallest axis-aligned rectangle enclosing its evidence boxes, divided by page area. For evidence on several pages, we sum the rectangle areas across distinct evidence pages and divide by their combined page area. \Cref{tab:related-work} reports the median across the measured questions. Its Diagnostics columns refer to resources released by the benchmark authors.

When several annotations are available, we use the set that includes the visual marks or surrounding text needed to interpret the answer. For ChartQA and InfographicVQA we use DRAGON's visual evidence boxes~\citep{iyengar2026dragon}. For DUDE and MMLongBench-Doc we include the field label or supporting clause. DocVQA uses the text boxes from TRIG-Bench~\citep{trig2025}. MMDocBench, LongDocURL, and DocGallery use their original reasoning boxes, single-page rationale regions, and step-linked boxes. For TAT-DQA we map cited facts to page words. For DocHop-QA we match every cited passage to the original article. For M3DocVQA and MADQA they cover only the answer words.\looseness=-1

For the model-assisted localizations, we used a vision-language model to locate question-specific regions on the original images and checked the overlays against the questions and reference answers. These boxes were not verified by an independent annotator. Span is measured on 3 to 1,583 questions per comparison benchmark, and on fewer than ten for SlideVQA, CoSyn, M-LongDoc, M3DocVQA, MMCR, CRIT, and DocHop. On the 11 SynthDocBench questions, for example, the entire cited chart occupies a median of 8.35\% of its page, while the question-specific regions have a median Span of 3.69\%.

\subsection{Record Format and Languages}
\label{sec:appendix_records}
Each question is stored with its text, the JSON schema of its answer, the reference answer, its hops, a reference solution in prose, and its evidence regions. A hop records its type, a short description, the hops it depends on, and the evidence regions it reads. An evidence region is an axis-aligned box in pixel coordinates of the original image. The 932 questions comprise 5,961 hops. The question is in Chinese for 828 questions and in English for 104. Every question ends with an answer-format block in Chinese that lists the fields of the JSON answer and gives an example with placeholder values. The pages are mostly in Chinese or English; some are bilingual, and a few are in Japanese or German.\looseness=-1

\clearpage %
\section{Case Studies}
\label{sec:appendix_cases}
\begin{figure*}[p]
\centering
\includegraphics[page=1,height=0.93\textheight]{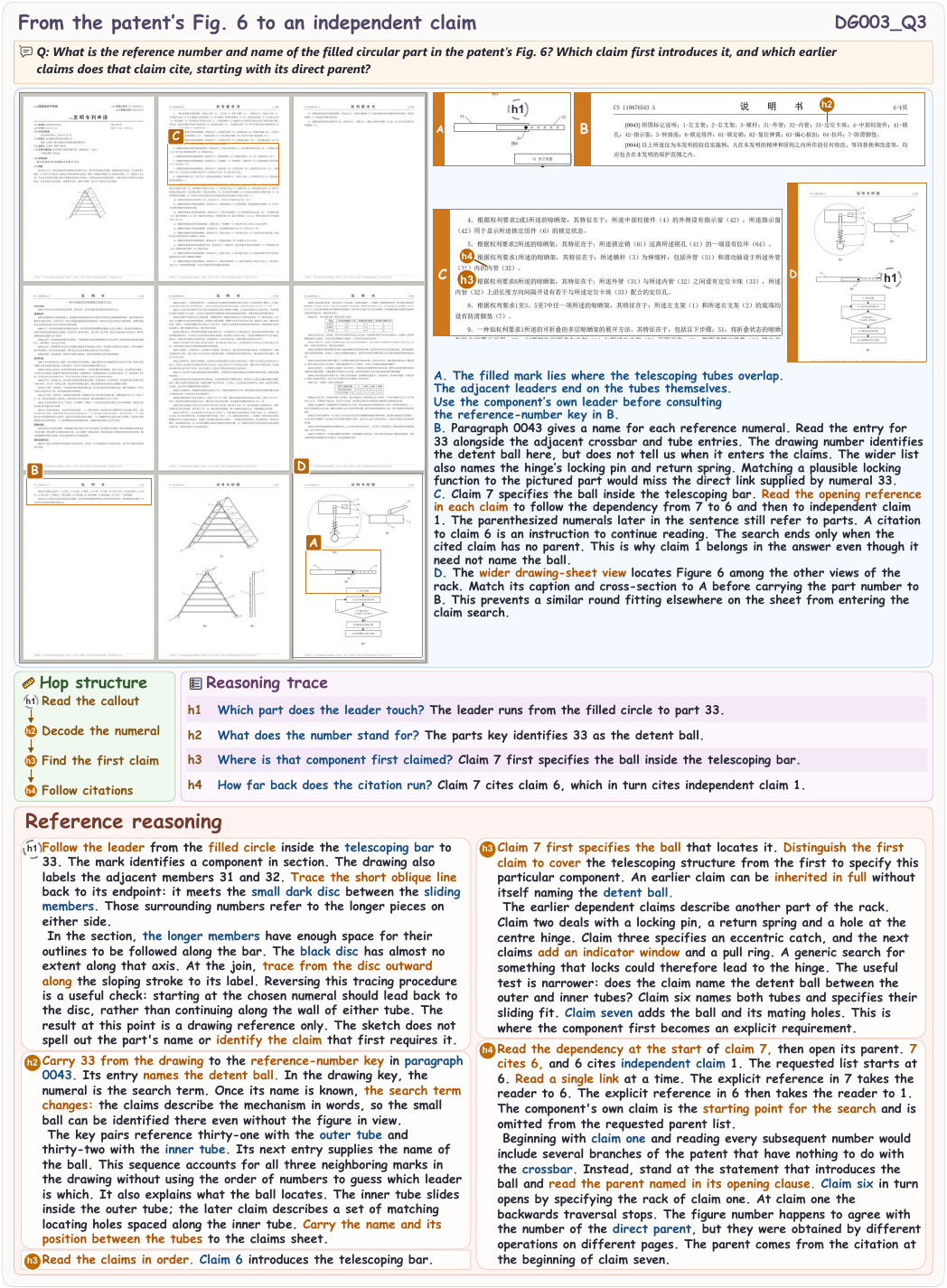}
\caption{\textbf{From the patent’s Fig. 6 to an independent claim} (DG003\_Q3, 4 hops).}
\label{fig:ex1}
\backtocases
\end{figure*}

Each case study fills one page, and the case studies form two parts. \Crefrange{fig:ex1}{fig:ex30} show how a question is solved, hop by hop. A page gives the question, the document with the evidence regions of the question, enlarged excerpts of these regions with notes on what is read from them, the operation of every hop, a reasoning trace with the result of every hop, and the reference reasoning in full. The 30 questions come from 30 documents and have 3 to 9 hops.

\Crefrange{fig:case1}{fig:case54} show how models answer. A page gives the question, the page with its evidence regions and excerpts, the reference answer, the answers of two or three models with excerpts of their reasoning and their approach, and an analysis of what the question requires. \Crefrange{fig:case1}{fig:case22} take two questions from each document domain. \Crefrange{fig:case23}{fig:case39} show questions that every model shown answers correctly, \crefrange{fig:case40}{fig:case49} questions on which the models shown disagree, and \crefrange{fig:case50}{fig:case54} questions that every model shown answers incorrectly.

The pages give every question in a shortened English wording; the models receive the full question with its answer format (\cref{sec:appendix_records}). Eight questions appear in both parts, where they were shortened separately, so their wording differs between the two pages. The colours of the blocks differ from page to page and carry no meaning.

\subsection*{List of Case Studies}
\phantomsection\label{sec:case_list}
\begingroup\footnotesize\setlength{\baselineskip}{10.15pt}\hypersetup{linkcolor=black}
\casegroup{Questions and their reasoning chains}
\caseline{fig:ex1}{From the patent’s Fig. 6 to an independent claim}
\caseline{fig:ex2}{Which feast is closest to the Sun’s passage over Cor Leonis?}
\caseline{fig:ex3}{Dating pit H21 after a field correction}
\caseline{fig:ex4}{Which locomotives were waiting at midnight?}
\caseline{fig:ex5}{Did the boats sail through the gate in the required direction?}
\caseline{fig:ex6}{Where does an upstairs service room cross a dwelling boundary?}
\caseline{fig:ex7}{Which corrected hose is longest?}
\caseline{fig:ex8}{Dating the ash pits that cut the floor of F8}
\caseline{fig:ex9}{Which clinic can a driver reach on 15 October?}
\caseline{fig:ex10}{Which rock sample dates the tungsten-bearing contact?}
\caseline{fig:ex11}{Following an axle through two stages of assembly}
\caseline{fig:ex12}{Which extraction drained faster?}
\caseline{fig:ex13}{Which wet stations reported falling pressure?}
\caseline{fig:ex14}{Which ski runs lose access after the wind closes the lifts?}
\caseline{fig:ex15}{When does section 111 face direct glare at kickoff?}
\caseline{fig:ex16}{Making an accessible train-to-bus connection}
\caseline{fig:ex17}{Which teeth were already missing at the first visit?}
\caseline{fig:ex18}{What does it cost to retrieve the inspected container?}
\caseline{fig:ex19}{Where does the sight corridor set the building height?}
\caseline{fig:ex20}{How much does the bell Jim requested weigh?}
\caseline{fig:ex21}{Which addresses survive the circuit review?}
\caseline{fig:ex22}{Which harbour can Blue reach with each order of play?}
\caseline{fig:ex23}{Who corrected the apprentice's age?}
\caseline{fig:ex24}{Which ridge segment meets both slope limits?}
\caseline{fig:ex25}{Which qualifying home has the lowest total price?}
\caseline{fig:ex26}{Which side of the station houses Lin Wu's experiment?}
\caseline{fig:ex27}{How much is due for the maize delivery?}
\caseline{fig:ex28}{How much uninterrupted work fits inside the lunar shadow?}
\caseline{fig:ex29}{Which residents fall outside the winter Level 5 list?}
\caseline{fig:ex30}{What remains to be installed at 14:20?}
\casegroup{Model answers by document domain}
\caseline{fig:case1}{The depth of a grave floor}
\caseline{fig:case2}{Company names on a shared timeline}
\caseline{fig:case3}{Time lost to passing stops}
\caseline{fig:case4}{Who still needs to evacuate?}
\caseline{fig:case5}{A protected view and a building limit}
\caseline{fig:case6}{The highest qualifying apartment}
\caseline{fig:case7}{A student's relative weakness}
\caseline{fig:case8}{Scoring a laboratory bench}
\caseline{fig:case9}{Dating a magnetic reversal}
\caseline{fig:case10}{Reproducing a sensor correction}
\caseline{fig:case11}{Missing teeth at the first visit}
\caseline{fig:case12}{When will the feed bag run empty?}
\caseline{fig:case13}{Three sources of an ownership share}
\caseline{fig:case14}{Import VAT on a shipment item}
\caseline{fig:case15}{A grain delivery settlement}
\caseline{fig:case16}{The largest trade on the ticker tape}
\caseline{fig:case17}{Accessible entry to the upper stands}
\caseline{fig:case18}{Frame rate and pixel throughput}
\caseline{fig:case19}{The longest hose in the assembly}
\caseline{fig:case20}{Capacity after a colour changeover}
\caseline{fig:case21}{Which lineups finish reliably on time?}
\caseline{fig:case22}{An illustrated crossword clue}
\casegroup{Representative successes}
\caseline{fig:case23}{A sale price and a gift threshold}
\caseline{fig:case24}{A reservoir's remaining capacity}
\caseline{fig:case25}{Locating the crane's hinge axis}
\caseline{fig:case26}{Comparing two pump discharges}
\caseline{fig:case27}{Vessels excluded by the lock sill}
\caseline{fig:case28}{Reserve-grade vineyard blocks}
\caseline{fig:case29}{The earliest arrival at the ski summit}
\caseline{fig:case30}{Dating an ash pit before comparing depths}
\caseline{fig:case31}{Hydropower at the selected dam}
\caseline{fig:case32}{Rainfall under warm, dry conditions}
\caseline{fig:case33}{Bedding volume for a buried pipe}
\caseline{fig:case34}{How many heat-storage modules are needed?}
\caseline{fig:case35}{Slip rate from an offset lava flow}
\caseline{fig:case36}{A daily window across midnight}
\caseline{fig:case37}{Rooflights before and after revision C}
\caseline{fig:case38}{Step-free access on a Saturday}
\caseline{fig:case39}{The missing fastener on a lathe}
\casegroup{Where models disagree}
\caseline{fig:case40}{The denominator before a bond drawing}
\caseline{fig:case41}{When both lifts are unavailable}
\caseline{fig:case42}{The fall of a closed ski segment}
\caseline{fig:case43}{A rail connection after a cancellation}
\caseline{fig:case44}{What is the local time for the second plate's city?}
\caseline{fig:case45}{A continuous crane-lift window}
\caseline{fig:case46}{Re-entry after an orchard treatment}
\caseline{fig:case47}{The first year a bridge crack exceeded its limit}
\caseline{fig:case48}{A regatta ruling that changes the podium}
\caseline{fig:case49}{Finding the actual stair entrance}
\casegroup{Shared failures}
\caseline{fig:case50}{The last batter and the rest rule}
\caseline{fig:case51}{How many paper figures stay connected?}
\caseline{fig:case52}{Two windows facing an angled wall}
\caseline{fig:case53}{Which side is the kayak meeting point on?}
\caseline{fig:case54}{A wheel stoppage after the snapshot}
\par\endgroup

\clearpage
\clearpage
\begin{figure*}[p]
\centering
\includegraphics[page=2,height=0.93\textheight]{construction_pages.pdf}
\caption{\textbf{Which feast is closest to the Sun’s passage over Cor Leonis?} (DG066\_Q6, 5 hops).}
\label{fig:ex2}
\backtocases
\end{figure*}
\clearpage
\begin{figure*}[p]
\centering
\includegraphics[page=3,height=0.93\textheight]{construction_pages.pdf}
\caption{\textbf{Dating pit H21 after a field correction} (DG004\_Q1, 6 hops).}
\label{fig:ex3}
\backtocases
\end{figure*}
\clearpage
\begin{figure*}[p]
\centering
\includegraphics[page=4,height=0.93\textheight]{construction_pages.pdf}
\caption{\textbf{Which locomotives were waiting at midnight?} (DG023\_Q9, 6 hops).}
\label{fig:ex4}
\backtocases
\end{figure*}
\clearpage
\begin{figure*}[p]
\centering
\includegraphics[page=5,height=0.93\textheight]{construction_pages.pdf}
\caption{\textbf{Did the boats sail through the gate in the required direction?} (DG041\_Q2, 9 hops).}
\label{fig:ex5}
\backtocases
\end{figure*}
\clearpage
\begin{figure*}[p]
\centering
\includegraphics[page=6,height=0.93\textheight]{construction_pages.pdf}
\caption{\textbf{Where does an upstairs service room cross a dwelling boundary?} (DG096\_Q8, 3 hops).}
\label{fig:ex6}
\backtocases
\end{figure*}
\clearpage
\begin{figure*}[p]
\centering
\includegraphics[page=7,height=0.93\textheight]{construction_pages.pdf}
\caption{\textbf{Which corrected hose is longest?} (DG115\_Q3, 4 hops).}
\label{fig:ex7}
\backtocases
\end{figure*}
\clearpage
\begin{figure*}[p]
\centering
\includegraphics[page=8,height=0.93\textheight]{construction_pages.pdf}
\caption{\textbf{Dating the ash pits that cut the floor of F8} (DG070\_Q5, 9 hops).}
\label{fig:ex8}
\backtocases
\end{figure*}
\clearpage
\begin{figure*}[p]
\centering
\includegraphics[page=9,height=0.93\textheight]{construction_pages.pdf}
\caption{\textbf{Which clinic can a driver reach on 15 October?} (DG010\_Q8, 9 hops).}
\label{fig:ex9}
\backtocases
\end{figure*}
\clearpage
\begin{figure*}[p]
\centering
\includegraphics[page=10,height=0.93\textheight]{construction_pages.pdf}
\caption{\textbf{Which rock sample dates the tungsten-bearing contact?} (DG014\_Q8, 9 hops).}
\label{fig:ex10}
\backtocases
\end{figure*}
\clearpage
\begin{figure*}[p]
\centering
\includegraphics[page=11,height=0.93\textheight]{construction_pages.pdf}
\caption{\textbf{Following an axle through two stages of assembly} (DG018\_Q2, 7 hops).}
\label{fig:ex11}
\backtocases
\end{figure*}
\clearpage
\begin{figure*}[p]
\centering
\includegraphics[page=12,height=0.93\textheight]{construction_pages.pdf}
\caption{\textbf{Which extraction drained faster?} (DG021\_Q9, 9 hops).}
\label{fig:ex12}
\backtocases
\end{figure*}
\clearpage
\begin{figure*}[p]
\centering
\includegraphics[page=13,height=0.93\textheight]{construction_pages.pdf}
\caption{\textbf{Which wet stations reported falling pressure?} (DG026\_Q3, 7 hops).}
\label{fig:ex13}
\backtocases
\end{figure*}
\clearpage
\begin{figure*}[p]
\centering
\includegraphics[page=14,height=0.93\textheight]{construction_pages.pdf}
\caption{\textbf{Which ski runs lose access after the wind closes the lifts?} (DG031\_Q2, 9 hops).}
\label{fig:ex14}
\backtocases
\end{figure*}
\clearpage
\begin{figure*}[p]
\centering
\includegraphics[page=15,height=0.93\textheight]{construction_pages.pdf}
\caption{\textbf{When does section 111 face direct glare at kickoff?} (DG040\_Q2, 6 hops).}
\label{fig:ex15}
\backtocases
\end{figure*}
\clearpage
\begin{figure*}[p]
\centering
\includegraphics[page=16,height=0.93\textheight]{construction_pages.pdf}
\caption{\textbf{Making an accessible train-to-bus connection} (DG060\_Q8, 9 hops).}
\label{fig:ex16}
\backtocases
\end{figure*}
\clearpage
\begin{figure*}[p]
\centering
\includegraphics[page=17,height=0.93\textheight]{construction_pages.pdf}
\caption{\textbf{Which teeth were already missing at the first visit?} (DG063\_Q6, 7 hops).}
\label{fig:ex17}
\backtocases
\end{figure*}
\clearpage
\begin{figure*}[p]
\centering
\includegraphics[page=18,height=0.93\textheight]{construction_pages.pdf}
\caption{\textbf{What does it cost to retrieve the inspected container?} (DG064\_Q5, 7 hops).}
\label{fig:ex18}
\backtocases
\end{figure*}
\clearpage
\begin{figure*}[p]
\centering
\includegraphics[page=19,height=0.93\textheight]{construction_pages.pdf}
\caption{\textbf{Where does the sight corridor set the building height?} (DG071\_Q3, 7 hops).}
\label{fig:ex19}
\backtocases
\end{figure*}
\clearpage
\begin{figure*}[p]
\centering
\includegraphics[page=20,height=0.93\textheight]{construction_pages.pdf}
\caption{\textbf{How much does the bell Jim requested weigh?} (DG089\_Q4, 4 hops).}
\label{fig:ex20}
\backtocases
\end{figure*}
\clearpage
\begin{figure*}[p]
\centering
\includegraphics[page=21,height=0.93\textheight]{construction_pages.pdf}
\caption{\textbf{Which addresses survive the circuit review?} (DG101\_Q5, 4 hops).}
\label{fig:ex21}
\backtocases
\end{figure*}
\clearpage
\begin{figure*}[p]
\centering
\includegraphics[page=22,height=0.93\textheight]{construction_pages.pdf}
\caption{\textbf{Which harbour can Blue reach with each order of play?} (DG002\_Q1, 8 hops).}
\label{fig:ex22}
\backtocases
\end{figure*}
\clearpage
\begin{figure*}[p]
\centering
\includegraphics[page=23,height=0.93\textheight]{construction_pages.pdf}
\caption{\textbf{Who corrected the apprentice's age?} (DG007\_Q3, 7 hops).}
\label{fig:ex23}
\backtocases
\end{figure*}
\clearpage
\begin{figure*}[p]
\centering
\includegraphics[page=24,height=0.93\textheight]{construction_pages.pdf}
\caption{\textbf{Which ridge segment meets both slope limits?} (DG019\_Q1, 4 hops).}
\label{fig:ex24}
\backtocases
\end{figure*}
\clearpage
\begin{figure*}[p]
\centering
\includegraphics[page=25,height=0.93\textheight]{construction_pages.pdf}
\caption{\textbf{Which qualifying home has the lowest total price?} (DG030\_Q6, 6 hops).}
\label{fig:ex25}
\backtocases
\end{figure*}
\clearpage
\begin{figure*}[p]
\centering
\includegraphics[page=26,height=0.93\textheight]{construction_pages.pdf}
\caption{\textbf{Which side of the station houses Lin Wu's experiment?} (DG039\_Q7, 6 hops).}
\label{fig:ex26}
\backtocases
\end{figure*}
\clearpage
\begin{figure*}[p]
\centering
\includegraphics[page=27,height=0.93\textheight]{construction_pages.pdf}
\caption{\textbf{How much is due for the maize delivery?} (DG061\_Q1, 8 hops).}
\label{fig:ex27}
\backtocases
\end{figure*}
\clearpage
\begin{figure*}[p]
\centering
\includegraphics[page=28,height=0.93\textheight]{construction_pages.pdf}
\caption{\textbf{How much uninterrupted work fits inside the lunar shadow?} (DG068\_Q3, 8 hops).}
\label{fig:ex28}
\backtocases
\end{figure*}
\clearpage
\begin{figure*}[p]
\centering
\includegraphics[page=29,height=0.93\textheight]{construction_pages.pdf}
\caption{\textbf{Which residents fall outside the winter Level 5 list?} (DG075\_Q5, 8 hops).}
\label{fig:ex29}
\backtocases
\end{figure*}
\clearpage
\begin{figure*}[p]
\centering
\includegraphics[page=30,height=0.93\textheight]{construction_pages.pdf}
\caption{\textbf{What remains to be installed at 14:20?} (DG119\_Q2, 5 hops).}
\label{fig:ex30}
\backtocases
\end{figure*}

\clearpage
\begin{figure*}[p]
\centering
\includegraphics[page=1,height=0.93\textheight]{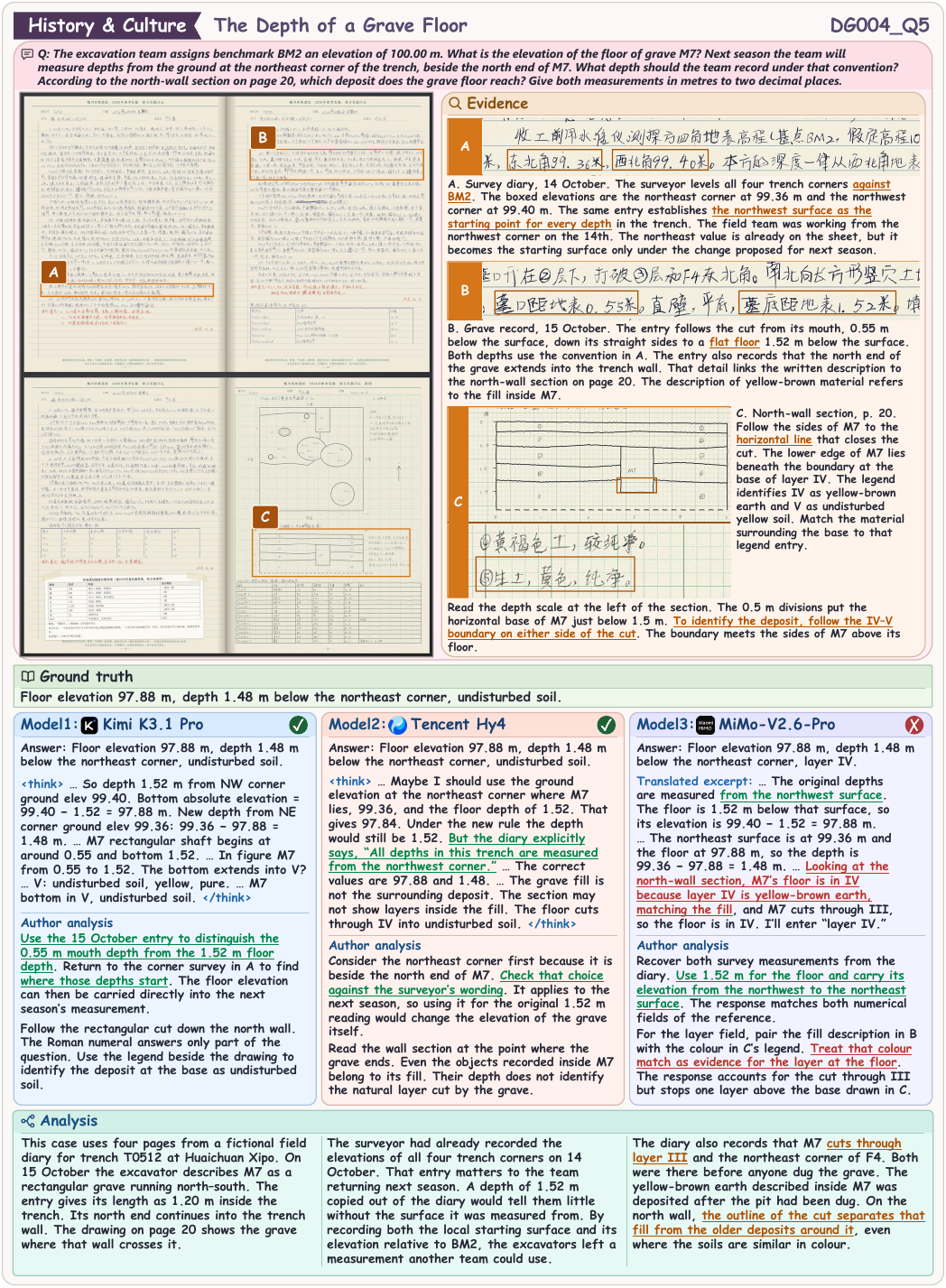}
\caption{\textbf{History \& Culture: the depth of a grave floor} (DG004\_Q5; Kimi K3.1 Pro, Tencent Hy4, MiMo-V2.6-Pro).}
\label{fig:case1}
\backtocases
\end{figure*}
\clearpage
\begin{figure*}[p]
\centering
\includegraphics[page=2,height=0.93\textheight]{case_pages_colour.pdf}
\caption{\textbf{History \& Culture: company names on a shared timeline} (DG092\_Q7; GLM-5.3-Flash, LongCat-2.5, Ling-3.2-Flash).}
\label{fig:case2}
\backtocases
\end{figure*}
\clearpage
\begin{figure*}[p]
\centering
\includegraphics[page=3,height=0.93\textheight]{case_pages_colour.pdf}
\caption{\textbf{Transportation \& Geography: time lost to passing stops} (DG023\_Q13; MiniMax-M3.1-Flash, Seed-2.1-Pro, Kimi K3.1 Pro).}
\label{fig:case3}
\backtocases
\end{figure*}
\clearpage
\begin{figure*}[p]
\centering
\includegraphics[page=4,height=0.93\textheight]{case_pages_colour.pdf}
\caption{\textbf{Transportation \& Geography: who still needs to evacuate?} (DG075\_Q5; Kimi K3.1 Pro, Seed-2.1-Pro, Qwen3.8-27B).}
\label{fig:case4}
\backtocases
\end{figure*}
\clearpage
\begin{figure*}[p]
\centering
\includegraphics[page=5,height=0.93\textheight]{case_pages_colour.pdf}
\caption{\textbf{Architecture \& Engineering: a protected view and a building limit} (DG071\_Q3; Ling-3.2-Flash, Kimi K3.1 Pro, LongCat-2.5).}
\label{fig:case5}
\backtocases
\end{figure*}
\clearpage
\begin{figure*}[p]
\centering
\includegraphics[page=6,height=0.93\textheight]{case_pages_colour.pdf}
\caption{\textbf{Architecture \& Engineering: the highest qualifying apartment} (DG098\_Q7; MiniMax-M3.1-Flash, Tencent Hy4, Kimi K3.1 Pro).}
\label{fig:case6}
\backtocases
\end{figure*}
\clearpage
\begin{figure*}[p]
\centering
\includegraphics[page=7,height=0.93\textheight]{case_pages_colour.pdf}
\caption{\textbf{Education \& Exams: a student's relative weakness} (DG006\_Q2; Ling-3.2-Flash, LongCat-2.5, DeepSeek-Flash).}
\label{fig:case7}
\backtocases
\end{figure*}
\clearpage
\begin{figure*}[p]
\centering
\includegraphics[page=8,height=0.93\textheight]{case_pages_colour.pdf}
\caption{\textbf{Education \& Exams: scoring a laboratory bench} (DG083\_Q3; GPT-6.1 Sol, Tencent Hy4).}
\label{fig:case8}
\backtocases
\end{figure*}
\clearpage
\begin{figure*}[p]
\centering
\includegraphics[page=9,height=0.93\textheight]{case_pages_colour.pdf}
\caption{\textbf{Scientific Publishing: dating a magnetic reversal} (DG099\_Q2; Ling-3.2-Flash, Tencent Hy4, LongCat-2.5).}
\label{fig:case9}
\backtocases
\end{figure*}
\clearpage
\begin{figure*}[p]
\centering
\includegraphics[page=10,height=0.93\textheight]{case_pages_colour.pdf}
\caption{\textbf{Scientific Publishing: reproducing a sensor correction} (DG107\_Q4; MiniMax-M3.1-Flash, Kimi K3.1 Pro, DeepSeek-Flash).}
\label{fig:case10}
\backtocases
\end{figure*}
\clearpage
\begin{figure*}[p]
\centering
\includegraphics[page=11,height=0.93\textheight]{case_pages_colour.pdf}
\caption{\textbf{Healthcare: missing teeth at the first visit} (DG063\_Q6; Ling-3.2-Flash, Step 5 Preview, LongCat-2.5).}
\label{fig:case11}
\backtocases
\end{figure*}
\clearpage
\begin{figure*}[p]
\centering
\includegraphics[page=12,height=0.93\textheight]{case_pages_colour.pdf}
\caption{\textbf{Healthcare: when will the feed bag run empty?} (DG079\_Q5; Tencent Hy4, Seed-2.1-Pro, LongCat-2.5).}
\label{fig:case12}
\backtocases
\end{figure*}
\clearpage
\begin{figure*}[p]
\centering
\includegraphics[page=13,height=0.93\textheight]{case_pages_colour.pdf}
\caption{\textbf{Law \& Administration: three sources of an ownership share} (DG051\_Q1; Seed-2.1-Pro, Kimi K3.1 Pro, MiMo-V2.6-Pro).}
\label{fig:case13}
\backtocases
\end{figure*}
\clearpage
\begin{figure*}[p]
\centering
\includegraphics[page=14,height=0.93\textheight]{case_pages_colour.pdf}
\caption{\textbf{Law \& Administration: import VAT on a shipment item} (DG064\_Q2; Qwen3.8-27B, Seed-2.1-Pro, Ling-3.2-Flash).}
\label{fig:case14}
\backtocases
\end{figure*}
\clearpage
\begin{figure*}[p]
\centering
\includegraphics[page=15,height=0.93\textheight]{case_pages_colour.pdf}
\caption{\textbf{Finance \& Business: a grain delivery settlement} (DG061\_Q1; Ling-3.2-Flash, LongCat-2.5, Seed-2.1-Pro).}
\label{fig:case15}
\backtocases
\end{figure*}
\clearpage
\begin{figure*}[p]
\centering
\includegraphics[page=16,height=0.93\textheight]{case_pages_colour.pdf}
\caption{\textbf{Finance \& Business: the largest trade on the ticker tape} (DG076\_Q5; Gemini 4 Argon, GPT-6.1 Sol).}
\label{fig:case16}
\backtocases
\end{figure*}
\clearpage
\begin{figure*}[p]
\centering
\includegraphics[page=17,height=0.93\textheight]{case_pages_colour.pdf}
\caption{\textbf{Daily Services: accessible entry to the upper stands} (DG040\_Q5; DeepSeek-Flash, LongCat-2.5).}
\label{fig:case17}
\backtocases
\end{figure*}
\clearpage
\begin{figure*}[p]
\centering
\includegraphics[page=18,height=0.93\textheight]{case_pages_colour.pdf}
\caption{\textbf{Daily Services: frame rate and pixel throughput} (DG093\_Q3; Ling-3.2-Flash, LongCat-2.5, GLM-5.3-Flash).}
\label{fig:case18}
\backtocases
\end{figure*}
\clearpage
\begin{figure*}[p]
\centering
\includegraphics[page=19,height=0.93\textheight]{case_pages_colour.pdf}
\caption{\textbf{Production \& Operations: the longest hose in the assembly} (DG115\_Q3; Seed-2.1-Pro, Kimi K3.1 Pro, Ling-3.2-Flash).}
\label{fig:case19}
\backtocases
\end{figure*}
\clearpage
\begin{figure*}[p]
\centering
\includegraphics[page=20,height=0.93\textheight]{case_pages_colour.pdf}
\caption{\textbf{Production \& Operations: capacity after a colour changeover} (DG048\_Q1; Step 5 Preview, Ling-3.2-Flash, GLM-5.3-Flash).}
\label{fig:case20}
\backtocases
\end{figure*}
\clearpage
\begin{figure*}[p]
\centering
\includegraphics[page=21,height=0.93\textheight]{case_pages_colour.pdf}
\caption{\textbf{Other: which lineups finish reliably on time?} (DG037\_Q4; Ling-3.2-Flash, MiMo-V2.6-Pro, GLM-5.3-Flash).}
\label{fig:case21}
\backtocases
\end{figure*}
\clearpage
\begin{figure*}[p]
\centering
\includegraphics[page=22,height=0.93\textheight]{case_pages_colour.pdf}
\caption{\textbf{Other: an illustrated crossword clue} (DG091\_Q3; MiniMax-M3.1-Flash, Kimi K3.1 Pro).}
\label{fig:case22}
\backtocases
\end{figure*}
\clearpage
\begin{figure*}[p]
\centering
\includegraphics[page=23,height=0.93\textheight]{case_pages_colour.pdf}
\caption{\textbf{Representative success: a sale price and a gift threshold} (DG008\_Q5; Ling-3.2-Flash, Seed-2.1-Pro, LongCat-2.5).}
\label{fig:case23}
\backtocases
\end{figure*}
\clearpage
\begin{figure*}[p]
\centering
\includegraphics[page=24,height=0.93\textheight]{case_pages_colour.pdf}
\caption{\textbf{Representative success: a reservoir's remaining capacity} (DG019\_Q2; Step 5 Preview, LongCat-2.5, Ling-3.2-Flash).}
\label{fig:case24}
\backtocases
\end{figure*}
\clearpage
\begin{figure*}[p]
\centering
\includegraphics[page=25,height=0.93\textheight]{case_pages_colour.pdf}
\caption{\textbf{Representative success: locating the crane's hinge axis} (DG018\_Q1; LongCat-2.5, Kimi K3.1 Pro, Seed-2.1-Pro).}
\label{fig:case25}
\backtocases
\end{figure*}
\clearpage
\begin{figure*}[p]
\centering
\includegraphics[page=26,height=0.93\textheight]{case_pages_colour.pdf}
\caption{\textbf{Representative success: comparing two pump discharges} (DG021\_Q9; Kimi K3.1 Pro, LongCat-2.5, Ling-3.2-Flash).}
\label{fig:case26}
\backtocases
\end{figure*}
\clearpage
\begin{figure*}[p]
\centering
\includegraphics[page=27,height=0.93\textheight]{case_pages_colour.pdf}
\caption{\textbf{Representative success: vessels excluded by the lock sill} (DG038\_Q1; MiniMax-M3.1-Flash, Kimi K3.1 Pro, LongCat-2.5).}
\label{fig:case27}
\backtocases
\end{figure*}
\clearpage
\begin{figure*}[p]
\centering
\includegraphics[page=28,height=0.93\textheight]{case_pages_colour.pdf}
\caption{\textbf{Representative success: reserve-grade vineyard blocks} (DG052\_Q4; Step 5 Preview, Kimi K3.1 Pro, Seed-2.1-Pro).}
\label{fig:case28}
\backtocases
\end{figure*}
\clearpage
\begin{figure*}[p]
\centering
\includegraphics[page=29,height=0.93\textheight]{case_pages_colour.pdf}
\caption{\textbf{Representative success: the earliest arrival at the ski summit} (DG058\_Q3; Step 5 Preview, MiMo-V2.6-Pro, Seed-2.1-Pro).}
\label{fig:case29}
\backtocases
\end{figure*}
\clearpage
\begin{figure*}[p]
\centering
\includegraphics[page=30,height=0.93\textheight]{case_pages_colour.pdf}
\caption{\textbf{Representative success: dating an ash pit before comparing depths} (DG070\_Q5; MiniMax-M3.1-Flash, Ling-3.2-Flash, GLM-5.3-Flash).}
\label{fig:case30}
\backtocases
\end{figure*}
\clearpage
\begin{figure*}[p]
\centering
\includegraphics[page=31,height=0.93\textheight]{case_pages_colour.pdf}
\caption{\textbf{Representative success: hydropower at the selected dam} (DG074\_Q3; Ling-3.2-Flash, MiMo-V2.6-Pro, Kimi K3.1 Pro).}
\label{fig:case31}
\backtocases
\end{figure*}
\clearpage
\begin{figure*}[p]
\centering
\includegraphics[page=32,height=0.93\textheight]{case_pages_colour.pdf}
\caption{\textbf{Representative success: rainfall under warm, dry conditions} (DG059\_Q8; LongCat-2.5, Ling-3.2-Flash, Kimi K3.1 Pro).}
\label{fig:case32}
\backtocases
\end{figure*}
\clearpage
\begin{figure*}[p]
\centering
\includegraphics[page=33,height=0.93\textheight]{case_pages_colour.pdf}
\caption{\textbf{Representative success: bedding volume for a buried pipe} (DG100\_Q6; Kimi K3.1 Pro, Seed-2.1-Pro, Ling-3.2-Flash).}
\label{fig:case33}
\backtocases
\end{figure*}
\clearpage
\begin{figure*}[p]
\centering
\includegraphics[page=34,height=0.93\textheight]{case_pages_colour.pdf}
\caption{\textbf{Representative success: how many heat-storage modules are needed?} (DG102\_Q4; Kimi K3.1 Pro, LongCat-2.5, MiMo-V2.6-Pro).}
\label{fig:case34}
\backtocases
\end{figure*}
\clearpage
\begin{figure*}[p]
\centering
\includegraphics[page=35,height=0.93\textheight]{case_pages_colour.pdf}
\caption{\textbf{Representative success: slip rate from an offset lava flow} (DG104\_Q6; Step 5 Preview, Kimi K3.1 Pro, Seed-2.1-Pro).}
\label{fig:case35}
\backtocases
\end{figure*}
\clearpage
\begin{figure*}[p]
\centering
\includegraphics[page=36,height=0.93\textheight]{case_pages_colour.pdf}
\caption{\textbf{Representative success: a daily window across midnight} (DG087\_Q2; LongCat-2.5, Step 5 Preview, Kimi K3.1 Pro).}
\label{fig:case36}
\backtocases
\end{figure*}
\clearpage
\begin{figure*}[p]
\centering
\includegraphics[page=37,height=0.93\textheight]{case_pages_colour.pdf}
\caption{\textbf{Representative success: rooflights before and after revision C} (DG009\_Q6; GLM-5.3-Flash, MiniMax-M3.1-Flash, Ling-3.2-Flash).}
\label{fig:case37}
\backtocases
\end{figure*}
\clearpage
\begin{figure*}[p]
\centering
\includegraphics[page=38,height=0.93\textheight]{case_pages_colour.pdf}
\caption{\textbf{Representative success: step-free access on a Saturday} (DG005\_Q5; Seed-2.1-Pro, GPT-6.1 Sol).}
\label{fig:case38}
\backtocases
\end{figure*}
\clearpage
\begin{figure*}[p]
\centering
\includegraphics[page=39,height=0.93\textheight]{case_pages_colour.pdf}
\caption{\textbf{Representative success: the missing fastener on a lathe} (DG119\_Q2; Kimi K3.1 Pro, GPT-6.1 Sol).}
\label{fig:case39}
\backtocases
\end{figure*}
\clearpage
\begin{figure*}[p]
\centering
\includegraphics[page=40,height=0.93\textheight]{case_pages_colour.pdf}
\caption{\textbf{Where models disagree: the denominator before a bond drawing} (DG016\_Q4; Tencent Hy4, GLM-5.3-Flash, Step 5 Preview).}
\label{fig:case40}
\backtocases
\end{figure*}
\clearpage
\begin{figure*}[p]
\centering
\includegraphics[page=41,height=0.93\textheight]{case_pages_colour.pdf}
\caption{\textbf{Where models disagree: when both lifts are unavailable} (DG053\_Q3; Qwen3.8-27B, MiniMax-M3.1-Flash, Kimi K3.1 Pro).}
\label{fig:case41}
\backtocases
\end{figure*}
\clearpage
\begin{figure*}[p]
\centering
\includegraphics[page=42,height=0.93\textheight]{case_pages_colour.pdf}
\caption{\textbf{Where models disagree: the fall of a closed ski segment} (DG031\_Q6; Seed-2.1-Turbo, Qwen3.8-27B, Kimi K3.1 Pro).}
\label{fig:case42}
\backtocases
\end{figure*}
\clearpage
\begin{figure*}[p]
\centering
\includegraphics[page=43,height=0.93\textheight]{case_pages_colour.pdf}
\caption{\textbf{Where models disagree: a rail connection after a cancellation} (DG060\_Q3; Qwen3.8-27B, MiniMax-M3.1-Flash, Seed-2.1-Pro).}
\label{fig:case43}
\backtocases
\end{figure*}
\clearpage
\begin{figure*}[p]
\centering
\includegraphics[page=44,height=0.93\textheight]{case_pages_colour.pdf}
\caption{\textbf{Where models disagree: what is the local time for the second plate's city?} (DG066\_Q4; DeepSeek-Flash, Qwen3.8-27B, Tencent Hy4).}
\label{fig:case44}
\backtocases
\end{figure*}
\clearpage
\begin{figure*}[p]
\centering
\includegraphics[page=45,height=0.93\textheight]{case_pages_colour.pdf}
\caption{\textbf{Where models disagree: a continuous crane-lift window} (DG054\_Q7; MiMo-V2.6-Pro, Qwen3.8-27B, GLM-5.3-Flash).}
\label{fig:case45}
\backtocases
\end{figure*}
\clearpage
\begin{figure*}[p]
\centering
\includegraphics[page=46,height=0.93\textheight]{case_pages_colour.pdf}
\caption{\textbf{Where models disagree: re-entry after an orchard treatment} (DG045\_Q1; Seed-2.1-Pro, Ling-3.2-Flash, MiMo-V2.6-Pro).}
\label{fig:case46}
\backtocases
\end{figure*}
\clearpage
\begin{figure*}[p]
\centering
\includegraphics[page=47,height=0.93\textheight]{case_pages_colour.pdf}
\caption{\textbf{Where models disagree: the first year a bridge crack exceeded its limit} (DG032\_Q5; Step 5 Preview, GLM-5.3-Flash, Seed-2.1-Pro).}
\label{fig:case47}
\backtocases
\end{figure*}
\clearpage
\begin{figure*}[p]
\centering
\includegraphics[page=48,height=0.93\textheight]{case_pages_colour.pdf}
\caption{\textbf{Where models disagree: a regatta ruling that changes the podium} (DG041\_Q6; Kimi K3.1 Pro, DeepSeek-Flash).}
\label{fig:case48}
\backtocases
\end{figure*}
\clearpage
\begin{figure*}[p]
\centering
\includegraphics[page=49,height=0.93\textheight]{case_pages_colour.pdf}
\caption{\textbf{Where models disagree: finding the actual stair entrance} (DG073\_Q3; Kimi K3.1 Pro, DeepSeek-Flash).}
\label{fig:case49}
\backtocases
\end{figure*}
\clearpage
\begin{figure*}[p]
\centering
\includegraphics[page=50,height=0.93\textheight]{case_pages_colour.pdf}
\caption{\textbf{Shared failure: the last batter and the rest rule} (DG020\_Q1; GLM-5.3-Flash, Qwen3.8-27B).}
\label{fig:case50}
\backtocases
\end{figure*}
\clearpage
\begin{figure*}[p]
\centering
\includegraphics[page=51,height=0.93\textheight]{case_pages_colour.pdf}
\caption{\textbf{Shared failure: how many paper figures stay connected?} (DG090\_Q3; Qwen3.8-27B, GLM-5.3-Flash).}
\label{fig:case51}
\backtocases
\end{figure*}
\clearpage
\begin{figure*}[p]
\centering
\includegraphics[page=52,height=0.93\textheight]{case_pages_colour.pdf}
\caption{\textbf{Shared failure: two windows facing an angled wall} (DG118\_Q8; Qwen3.8-27B, GLM-5.3-Flash).}
\label{fig:case52}
\backtocases
\end{figure*}
\clearpage
\begin{figure*}[p]
\centering
\includegraphics[page=53,height=0.93\textheight]{case_pages_colour.pdf}
\caption{\textbf{Shared failure: which side is the kayak meeting point on?} (DG035\_Q7; Qwen3.8-27B, Kimi K3.1 Pro).}
\label{fig:case53}
\backtocases
\end{figure*}
\clearpage
\begin{figure*}[p]
\centering
\includegraphics[page=54,height=0.93\textheight]{case_pages_colour.pdf}
\caption{\textbf{Shared failure: a wheel stoppage after the snapshot} (DG056\_Q5; Kimi K3.1 Pro, DeepSeek-Flash).}
\label{fig:case54}
\backtocases
\end{figure*}
\clearpage

\clearpage
\end{document}